\PassOptionsToPackage{below}{placeins}
\PassOptionsToPackage{table,dvipsnames}{xcolor}
\documentclass{mindlab}

\usepackage{fix-cm}
\usepackage{amsmath}
\usepackage{newtxtext}
\usepackage{newtxmath}
\usepackage[varqu,varl,scaled=0.92]{zi4}

\DeclareCaptionFormat{custom}{{\sffamily\bfseries\textcolor{mindlabblue}{#1 #2}} #3}
\DeclareTextFontCommand{\textbf}{\bfseries}
\usepackage{algorithm}
\usepackage[noend]{algpseudocode}
\usepackage{array}
\usepackage{enumitem}
\usepackage{float}
\usepackage{flafter}
\usepackage{etoolbox}
\usepackage{needspace}
\usepackage{tabularx}
\usepackage{tikz}
\usepackage{xspace}
\usetikzlibrary{arrows.meta,backgrounds,calc,decorations.pathreplacing,fit,matrix,positioning,shapes.geometric}

\definecolor{mlBlue}{HTML}{1F3864}
\definecolor{mlBlueFill}{HTML}{DCE6F5}
\definecolor{mlBlueSoft}{HTML}{F0F4FA}
\definecolor{mlTeal}{HTML}{0B7A70}
\definecolor{mlTealFill}{HTML}{E0F2F0}
\definecolor{mlGreen}{HTML}{0F766E}
\definecolor{mlSlate}{HTML}{334155}
\definecolor{mlGray}{HTML}{64748B}
\definecolor{mlGrayFill}{HTML}{F1F5F9}
\definecolor{mlPanelBg}{HTML}{F8FAFC}
\definecolor{mlBorder}{HTML}{CBD5E1}
\definecolor{mlRowTint}{HTML}{F3F6FB}

\hypersetup{
  pdftitle={Multi-LoRA Training: Synchronization Is All Devices Don't Need},
  pdfauthor={Mind Lab},
  pdfsubject={Asynchronous Multi-LoRA Training Systems},
  linkcolor=mlBlue,
  citecolor=mlBlue,
  urlcolor=mlBlue
}

\newcolumntype{C}[1]{>{\centering\arraybackslash}m{#1}}
\newcolumntype{L}[1]{>{\raggedright\arraybackslash}m{#1}}
\newcolumntype{R}[1]{>{\raggedleft\arraybackslash}m{#1}}

\newcolumntype{Y}{>{\centering\arraybackslash}X}

\renewcommand{\topfraction}{0.92}

\renewcommand{\textfraction}{0.07}
\renewcommand{\floatpagefraction}{0.82}
\newcommand{\sys}{MintZero\xspace}
\newcommand{\qwen}{Qwen3.8-27B\xspace}
\newcommand{\qwensmall}{Qwen3.5-9B\xspace}
\newcommand{\qwentiny}{Qwen3-1.7B\xspace}

\makeatletter
\renewcommand{\mindlab@logo}{\includegraphics[trim=111pt 0pt 0pt 0pt,clip,height=12mm]{\mindlabasset{logo/source/mindlab-combination.pdf}}}
\makeatother
\title{Multi-LoRA Training: Synchronization Is All Devices Don't Need}
\author[*]{Nemo~Lv}
\author[*]{Rio~Yang}
\author{Nolan~Ho}
\author{Steven~Chiang}
\author{Kieran~Liu}
\author{Atlas~Zeng}
\author{Bosong~Yang}
\author{Kaijie~Chen}
\author{Andrew~Chen}
\author{Pony~Ma}
\affiliation{\small{Mind Lab}}
\contribution[*]{Equal contribution}
\date{November 2026}

\abstract{
\beginabstract\small
Concurrent LoRA fine-tuning multiplexes many independent tenant jobs over a shared foundation model. When the foundation model spans multiple GPUs, existing multi-LoRA training systems follow two paradigms that both stall on live workloads. \emph{Pipeline parallelism} partitions layers across sequential stages, where heavy vocabulary projection and loss calculation overload the final stage. Streaming requests of varying lengths compound this stage imbalance and leave pipeline bubbles that token scheduling cannot eliminate. \emph{Sharded data parallelism} reconstructs sharded layer weights through collective communication across GPUs. Concurrent LoRA requests vary widely in sequence length, batch size, and arrival timing, so barriers at every layer block fast GPUs behind the slowest peer. During multi-LoRA fine-tuning on a shared model, however, the backbone remains \emph{strictly frozen} and tenant adapters are \emph{mutually independent}. Every GPU can therefore execute training batches without synchronization across GPUs.

We present \textbf{\sys}, an asynchronous multi-LoRA training system that eliminates collective communication across GPUs throughout training. Each GPU fetches sharded base weights directly from peer GPU memory without peer participation and offloads compact adapter gradients to host shared memory after every microbatch. This design decouples adapters from specific GPUs. Any idle GPU can execute any session's next microbatch while optimizer updates run asynchronously on the host CPU. While preserving step ordering within each session, \sys balances load online without prior knowledge of future arrivals. The scheduler packs requests of varying lengths into multi-LoRA batches inside bounded GPU queues and migrates queued batches whenever a GPU becomes idle. Across \qwensmall and \qwen, when running a single session, \sys reaches $1.00\times$--$1.06\times$ the throughput of FSDP2, incurring zero degradation on standalone session requests. In concurrent training, \sys outperforms FSDP2 by up to $1.90\times$ when each request contains one sample per GPU and by up to $5.58\times$ when requests contain fewer samples than GPUs. Across both regimes, \sys achieves $1.04\times$--$1.45\times$ the throughput of FSDP2 equipped with multi-LoRA batching and asynchronous host optimization. By eliminating the remaining barrier at each optimizer step, \sys reaches $1.08\times$--$1.39\times$ the concurrent throughput of ODC adapted to LoRA with overlapped host optimization. Under online request arrivals, \sys achieves $1.19\times$--$1.29\times$ the throughput of LoRAFusion with offline MILP scheduling. Under bursty arrivals, \sys outperforms static GPU binding by $1.63\times$--$1.67\times$ and sustains $98.2\%$ active GPU utilization.

}

\begin{document}
\maketitle

\section{Introduction}
\label{sec:intro}

Post-training has become a continuous cloud service workload~\citep{zhao2024loraland,mint2026}. Low-Rank Adaptation (LoRA)~\citep{hu2022lora,dettmers2023qlora,liu2024dora} freezes the pretrained backbone and updates compact adapter matrices private to each tenant job. These adapters occupy well under $1\%$ of model memory~\citep{hu2022lora} while matching full fine-tuning quality on post-training tasks~\citep{schulman2025lorawithoutregret}. Building on this efficiency, cloud fine-tuning platforms~\citep{openai2024finetuning,fireworks2024finetuning,alibabacloud2026bailian,mint2026} increasingly host many concurrent LoRA training sessions over shared foundation models. Unlike offline fine-tuning of a single job~\citep{mangrulkar2022peft,zheng2024llamafactory}, live concurrent tenant workloads violate static batching assumptions. Requests arrive continuously with \emph{widely varying, a priori unknown sequence lengths}, and active concurrency fluctuates over time. Meanwhile, optimizer updates trigger asynchronously as individual sessions finish accumulating gradients across microbatches.

\begin{figure}[!t]
  \centering
  \includegraphics[width=\textwidth]{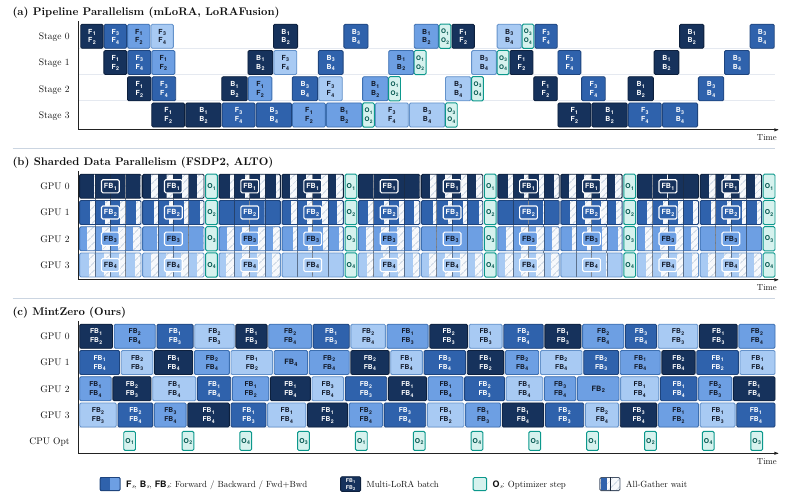}
  \caption{{\sffamily\bfseries Distributed multi-LoRA training paradigms across four GPUs} ($\mathbf{F}_s, \mathbf{B}_s, \mathbf{FB}_s, \mathbf{O}_s$: forward, backward, combined forward and backward, and optimizer step of session $s$). {\sffamily\bfseries (a)} Pipeline parallelism couples sequential stages and incurs bubbles from vocabulary projection on the final stage, stage optimizer steps, and step dependencies. {\sffamily\bfseries (b)} Sharded data parallelism inserts \texttt{All-Gather} waits within every layer on faster GPUs and pauses GPU compute during synchronous optimizer steps. {\sffamily\bfseries (c)} \textbf{\sys} reads sharded base weights on demand, packs ready samples across sessions into multi-LoRA batches on any free GPU, and updates adapter weights asynchronously on the host CPU.}
  \label{fig:paradigm-teaser}
\end{figure}

Existing multi-LoRA systems either target inference serving or inherit coupled execution across GPUs from training a single model. Multi-LoRA \emph{serving} engines~\citep{chen2024punica,sheng2024slora,wu2024dlora} batch forward passes without weight updates and page KV caches across requests. Training, by contrast, must save or recompute forward activations for backpropagation, accumulate gradients across microbatches, and maintain isolated optimizer states for each session. For distributed \emph{multi-LoRA training}, systems built on pipeline parallelism~\citep{ye2025mlora,zhu2026lorafusion} partition layers across sequential stages. Heavy vocabulary projection and cross-entropy loss calculation overload the final stage~\citep{yeung2025vocabpp} and leave imbalance bubbles that offline token packing cannot eliminate~\citep{zhu2026lorafusion}. Streaming request arrivals and pipeline flushes at optimizer steps stall stages even further (Figure~\ref{fig:paradigm-teaser}a). In sharded data and hybrid parallelism~\citep{zhao2023fsdp,yan2026plora,zuo2026alto}, systems couple GPUs through synchronous collectives at every layer. ALTO~\citep{zuo2026alto} places disjoint adapters on individual GPUs to avoid LoRA gradient \texttt{All-Reduce}. Even so, all GPUs still synchronize at FSDP \texttt{All-Gather} barriers during every layer's forward and backward passes (Figure~\ref{fig:paradigm-teaser}b). ALTO also binds each tenant's adapter state to a single owning GPU during execution. This fixed ownership strands request bursts on busy GPUs while peer GPUs sit idle.

Training multiple LoRA adapters over a shared model offers two structural properties that decouple execution both within and across GPUs. First, all active sessions share the \emph{exact same frozen backbone}. Each GPU can therefore pack training samples from multiple sessions into shared forward and backward passes over the base weights and compute each session's low-rank branch through multi-LoRA kernels. Packing samples across sessions amortizes base weight reads and saturates GPU compute units even when individual sessions submit small batches. Second, LoRA weights, gradients, and optimizer moments are \emph{compact and mutually disjoint across sessions}. Concurrent GPUs write to independent gradient buffers and can therefore advance across layers and steps without waiting for peers. When post-training all model parameters, ODC~\citep{wan2026odc} replaces FSDP layer collectives with point-to-point parameter server reads~\citep{li2014ps}, yet ODC retains a barrier at every minibatch to synchronize shared weight updates. Combining multi-LoRA batching with one-sided communication removes this minibatch barrier as well. GPUs fetch frozen base shards via one-sided reads and accumulate compact adapter gradients asynchronously in host shared memory. This design eliminates \emph{synchronization across GPUs both within layers and at optimizer steps}.

We design and build \textbf{\sys}, an asynchronous multi-LoRA training system that packs ready samples across active sessions into shared multi-LoRA batches (Figure~\ref{fig:paradigm-teaser}c). Each GPU advances batch by batch without waiting for peer GPUs. In Figure~\ref{fig:paradigm-teaser}c, for example, session $1$ submits three training samples within one optimizer step. \sys packs these three samples with ready samples from sessions $2$ and $4$ into multi-LoRA batches on \texttt{GPU\,0} ($\mathbf{FB}_1, \mathbf{FB}_2$), \texttt{GPU\,1} ($\mathbf{FB}_1, \mathbf{FB}_4$), and \texttt{GPU\,2} ($\mathbf{FB}_1, \mathbf{FB}_4$). Faster \texttt{GPU\,2} and \texttt{GPU\,0} finish first, offload their LoRA gradients to host memory, and immediately start their next batches ($\mathbf{FB}_2, \mathbf{FB}_3$ and $\mathbf{FB}_2, \mathbf{FB}_4$). Once \texttt{GPU\,1} finishes ($\mathbf{FB}_1, \mathbf{FB}_4$), it offloads gradients and starts ($\mathbf{FB}_2, \mathbf{FB}_3$) while the host runs session $1$'s optimizer update ($\mathbf{O}_1$) on \texttt{CPU\,Opt}. Throughout $\mathbf{O}_1$, all four GPUs continue executing multi-LoRA batches from sessions $2$, $3$, and $4$. Once $\mathbf{O}_1$ completes, samples from session $1$'s next step join subsequent GPU batches. This paper makes three contributions:

\begin{itemize}[leftmargin=14pt, itemsep=3pt, topsep=3pt]
  \item \textbf{Asynchronous multi-LoRA execution (\S\ref{sec:dataplane}).} \sys eliminates collective communication across GPUs throughout multi-LoRA training. Within each packed batch, a GPU fetches remote base weight shards on demand through fused one-sided reads without interrupting peer GPUs. The GPU simultaneously computes concurrent sessions' low-rank branches via multi-LoRA kernels. Immediately after each batch's backward pass, the GPU offloads all participating sessions' LoRA gradients to host shared memory and unpins those sessions' local adapter cache slots. Any free GPU can then execute subsequent microbatches for those sessions while the host CPU runs optimizer updates asynchronously.
  \item \textbf{Online multi-LoRA scheduling (\S\ref{sec:controlplane}).} Because any GPU can execute any session's microbatch, we design an online scheduler that requires no advance knowledge of future arrivals and enforces step ordering within each session. Naive greedy assignment overloads some GPUs with long sequences while leaving other GPUs idle, and each session must finish every microbatch of a step before updating adapter weights. To balance load online, the scheduler groups ready requests by sequence length into multi-LoRA batches inside bounded GPU queues. Whenever a GPU becomes idle, the scheduler steals unstarted tail batches from busy GPUs.
  \item \textbf{Comprehensive system evaluation (\S\ref{sec:eval}).} We evaluate \sys on \qwensmall and \qwen across $4$ and $8$ GPUs against synchronous FSDP2, ODC adapted to LoRA, and LoRAFusion. When running a single session, \sys matches FSDP2 on skewed workloads and reaches $1.01\times$--$1.06\times$ the throughput of FSDP2 on uniform batches by eliminating collective jitter across layers. Across concurrent workloads, \sys outperforms FSDP2 by up to $1.90\times$ when each request contains one sample per GPU and by up to $5.58\times$ when requests contain fewer samples than GPUs. By eliminating synchronous collective waves, \sys reaches $1.04\times$--$1.45\times$ the throughput of FSDP2 even when FSDP2 uses multi-LoRA batching and asynchronous host optimization. By removing the remaining barrier at each optimizer step, \sys further reaches $1.08\times$--$1.39\times$ the concurrent throughput of ODC adapted to LoRA with overlapped host optimization. Under online request arrivals, \sys reaches $1.19\times$--$1.29\times$ the throughput of LoRAFusion (scheduled offline via MILP). Under bursty arrivals, \sys outperforms static GPU binding by $1.63\times$--$1.67\times$ and sustains $98.2\%$ active GPU utilization over a $23.7\text{ min}$ trace.
\end{itemize}

\section{Background and Motivation}
\label{sec:background}

\subsection{Distributed Multi-LoRA Fine-Tuning}
\label{sec:bg_lineage}

Multiplexing concurrent LoRA adapters over a shared frozen backbone originated in \emph{inference serving}, where PetS~\citep{zhou2022pets}, Punica~\citep{chen2024punica}, and S-LoRA~\citep{sheng2024slora} introduced coordinated batching across tasks, segmented GEMMs across adapters, and unified paging to batch forward passes. Moving to distributed \emph{multi-LoRA training} introduces fundamentally tighter state and memory constraints. Forward activations saved or recomputed for backpropagation over varying sequence lengths dominate GPU memory. Meanwhile, each session accumulates gradients across microbatches within every optimizer step and updates isolated AdamW moments.

Three representative multi-LoRA training designs illustrate why existing systems remain bound by synchronization across GPUs:

\begin{enumerate}[leftmargin=16pt, itemsep=3pt, topsep=3pt]
  \item \textbf{Adapter interleaving over pipelines (mLoRA).} When training a single job across $D$ stages and $N$ microbatches, GPipe~\citep{huang2019gpipe} incurs a pipeline bubble ratio of $\frac{D-1}{N+D-1}$. Without splitting minibatches, mLoRA~\citep{ye2025mlora} interleaves $L$ concurrent LoRA jobs across stages to reduce this bubble ratio to $\max\!\left\{\frac{D-L}{D},\, 0\right\}$. This derivation of the bubble bound assumes equal forward duration across all $D$ stages and equal backward duration across all $D$ stages. Vocabulary projection and loss calculation overload the final stage, and coscheduled microbatches often differ widely in sequence length. Either condition stalls fast stages behind slow stages and brings back pipeline bubbles.
  \item \textbf{Offline MILP bin packing over pipelines (LoRAFusion).} LoRAFusion~\citep{zhu2026lorafusion} shows that variance in sequence length can degrade multi-LoRA throughput by roughly $30\%$. To mitigate this throughput loss, LoRAFusion pairs adapters that have long training sequences with those that have short ones. The system then solves a Mixed-Integer Linear Program (MILP) in two stages to pack balanced microbatches, merges samples greedily across batches, and runs fused Triton multi-LoRA kernels. LoRAFusion also analyzes FSDP and shows that ranks processing microbatches of varying lengths must synchronize before every layer, so step execution remains bounded by the slowest GPU~\citep{zhu2026lorafusion}. Even offline, heavy vocabulary projection and cross-entropy loss calculation overload the final stage~\citep{yeung2025vocabpp} and leave residual pipeline bubbles beyond the reach of token scheduling~\citep{zhu2026lorafusion}. Global MILP planning also requires knowing all future requests across the scheduling window ahead of time and breaks down under continuous online arrivals.
  \item \textbf{Rank-local adapter parallelism over FSDP (ALTO).} LoRA convergence favors small batch sizes for each adapter~\citep{schulman2025lorawithoutregret}, and these small batches leave standard FSDP ranks idle or bound by memory bandwidth. ALTO~\citep{zuo2026alto} distributes disjoint adapter sets with rank-local parameters and optimizers across ranks. Within each rank, ALTO batches requests from colocated jobs via decoupled grouped GEMMs. This design eliminates redundant adapter HBM reads and LoRA gradient \texttt{All-Reduce} collectives across ranks. Yet all ranks still synchronize at FSDP \texttt{All-Gather} barriers for base weights during every layer's forward and backward passes. Whenever sequence lengths or batch sizes differ across ranks, fast ranks wait at these barriers. Rank-local adapter ownership also strands online request bursts on busy GPUs even when peer GPUs sit idle (\S\ref{sec:eval_case}).
\end{enumerate}

In orthogonal work on post-training all parameters of a single model, ODC~\citep{wan2026odc} replaces collective FSDP \texttt{All-Gather} and \texttt{Reduce-Scatter} with independent point-to-point \texttt{gather} and \texttt{scatter-accumulate} operations. This design balances sequence lengths across microbatches within a single job's minibatch and relaxes synchronization from once per layer to once per minibatch. Because all GPUs update shared model parameters, ODC still enforces a barrier after the final microbatch of every minibatch. When individual LoRA sessions submit small batches, fast GPUs spend much of each step idle at that minibatch barrier (\S\ref{sec:eval_odc}). Combining one-sided reads of sharded base weights with multi-LoRA batching across sessions removes this remaining step barrier as well. Because the shared backbone remains \emph{strictly frozen} and tenant adapters are \emph{compact and mutually independent}, each GPU can offload adapter gradients to host shared memory without binding any adapter to a fixed GPU.

\subsection{Synchronization Bottlenecks in Online Workloads}
\label{sec:bg_walls}

Sharded multi-LoRA training systems encounter two sources of blocking on live concurrent workloads:

\paragraph{Collective waiting at every layer.}
In synchronous sharded data parallelism, every layer's forward and backward passes require all $W$ GPUs to enter a collective \texttt{All-Gather} barrier together. Over fast links, transferring a layer's weight shards takes far less time than layer computation, so faster GPUs spend most of their measured collective time waiting for slower peers to arrive~\citep{lin2025stragglers,wan2026odc}. Exact attention scales quadratically with sequence length~\citep{dao2022flashattention}, and packed sequence shapes vary across requests~\citep{krell2021packing,kundu2024packing}. When GPUs process short and long sequences concurrently, fast GPUs wait at every layer behind the peer handling the longest sequence. Splitting the backbone across more GPUs widens this straggler gap, so synchronous FSDP throughput can plateau or drop when the GPU count doubles (\S\ref{sec:eval_odc}).

\paragraph{Blocking around weight updates and request serialization.}
Control operations around weight updates and coarse session locking create a second serialization bottleneck across steps and tenants. First, adapter initialization, optimizer updates, and checkpoint saves touch only compact adapter state and finish much faster than long forward and backward passes, yet queuing these lightweight operations alongside those passes causes head-of-line blocking. A session's lightweight optimizer step queued behind a long batch waits far longer than the update itself takes and delays that session's next step. Second, some engines enforce step order within each session through coarse locks across sessions or the entire runtime. Such coarse locking serializes concurrent requests and leaves available GPUs idle during bursts.

\subsection{Overview and Design Goals}
\label{sec:bg_goals}

To eliminate both bottlenecks, \sys lets each GPU execute training batches independently while the host coordinates adapter state and request assignment. Four design goals guide \sys:

\begin{itemize}[leftmargin=24pt, itemsep=2pt, topsep=3pt]
  \item[(\textbf{G1})] \textbf{One-sided reads of sharded base weights on demand.} \sys shards the frozen backbone evenly across all $W$ GPUs for memory efficiency. Each GPU reads remote shards directly at interconnect speed without interrupting peers.
  \item[(\textbf{G2})] \textbf{Decoupling adapters from GPUs.} The host maintains master adapter weights and optimizer states in shared memory and runs CPU optimizer updates asynchronously. Each GPU caches active adapters in temporary slots and offloads LoRA gradients immediately after every microbatch.
  \item[(\textbf{G3})] \textbf{Online load balancing.} The scheduler packs and balances requests of varying lengths across GPUs online without advance workload knowledge or offline MILP solvers.
  \item[(\textbf{G4})] \textbf{Exact step semantics and lossless execution.} \sys preserves step ordering within each session, gradient normalization by token count, and synchronous convergence trajectories. When running a single session, \sys matches or exceeds FSDP throughput.
\end{itemize}

\section{Asynchronous Multi-LoRA Execution}
\label{sec:dataplane}

\begin{figure}[!t]
  \centering
  \includegraphics[width=\textwidth]{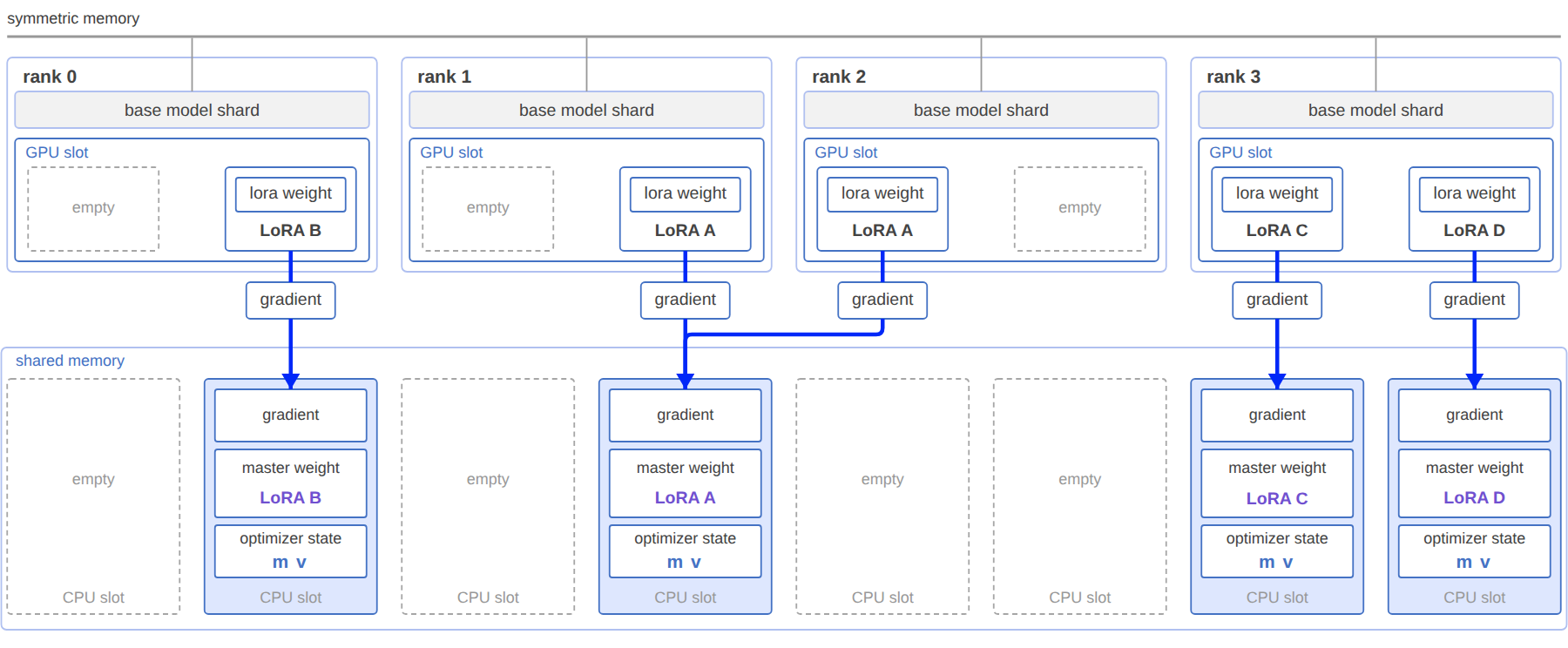}
  \caption{{\sffamily\bfseries \sys state ownership and asynchronous gradient flow.} Compute GPUs (top, \texttt{rank 0}--\texttt{rank 3}) hold disjoint $1/W$ shards of the frozen backbone in symmetric HBM regions mapped across peers and maintain temporary private adapter cache slots in local HBM. Host shared memory (bottom) stores each session's disjoint gradient buffers (\texttt{LoRA A}--\texttt{LoRA D} denote four active sessions, and each host \texttt{gradient} box represents $W$ separate GPU write buffers), while the CPU asynchronously sums gradients and updates master weights and AdamW moments ($m, v$).}
  \label{fig:architecture}
\end{figure}

Eliminating collectives across GPUs requires clear write ownership for every parameter and gradient buffer so GPUs never contend on shared state. As shown in Figure~\ref{fig:architecture}, \sys separates GPU execution from host state management. GPUs hold only frozen base shards and temporary adapter caches, while each session's master weights, accumulated gradients, and optimizer states reside in host shared memory.

\subsection{Base Sharding and Adapter Ownership}
\label{sec:dp_ownership}

Across $S$ active training sessions and $W$ GPUs, \sys partitions training state into four classes with disjoint writers (Figure~\ref{fig:architecture}):

\begin{enumerate}[leftmargin=16pt, itemsep=3pt, topsep=3pt]
  \item \textbf{Read-only base shards $\mathcal{W}_r$ (symmetric GPU memory).} Each GPU $r \in \{0,\dots,W-1\}$ holds a disjoint $1/W$ shard of the frozen backbone in symmetric GPU memory~\citep{nvidia2025nccl227}. This symmetric region maps a local HBM address window across peers for direct remote GPU reads over the interconnect. Because base parameters never mutate, peer GPUs read remote shards asynchronously at arbitrary instants without locks, epochs, or coherence barriers.
  \item \textbf{Canonical adapter weights and optimizer moments (host shared memory, single writer).} Host shared memory provides $M_{\text{cpu}}$ slots for active sessions ($S \le M_{\text{cpu}}$). For each session $s$, one canonical slot stores the adapter master weights $\Theta_s = (A_s, B_s)$, first and second AdamW moments $(m_s, v_s)$, and monotonic version counter $\nu_s$. Keeping these canonical states on the host leaves GPU memory completely free of optimizer state.
  \item \textbf{Disjoint gradient buffers $\{G_{s,0},\dots,G_{s,W-1}\}$ (one buffer per GPU, gradients reduced on the host).} \sys allocates $W$ disjoint gradient buffers for each session upfront in host shared memory to replace collective \texttt{All-Reduce}. GPU $r$ accumulates partial LoRA gradients exclusively into $G_{s,r}$. When an optimizer step triggers for session $s$, the host sums the gradients in each GPU's buffer ($\sum_r G_{s,r}$) directly in host DRAM.
  \item \textbf{GPU adapter cache ($M_{\text{gpu}}$ cache slots).} Each GPU maintains a bounded cache of $M_{\text{gpu}}$ slots for active adapters. Before executing a microbatch for session $s$, GPU $r$ checks the cached adapter version for session $s$ against $\nu_s$. On a cache miss or version bump, GPU $r$ lazily fetches the updated weights from host shared memory. Whenever $S > M_{\text{gpu}}$ and all cache slots are occupied, GPU $r$ evicts an unpinned cached adapter to free a slot.
\end{enumerate}

This tiered residency hierarchy (persistent store $\to$ $M_{\text{cpu}}$ host slots $\to$ $M_{\text{gpu}}$ GPU cache slots) parallels tiered adapter caching in multi-LoRA serving systems~\citep{sheng2024slora,mint2026} and eliminates duplicate optimizer state across GPUs.

\subsection{One-Sided Weight Gathering}
\label{sec:dp_gather}

\sys shards the frozen backbone evenly across all $W$ GPUs to preserve GPU memory for activation checkpoints on long sequences and batching across sessions. Conventional collectives require all $W$ GPUs to enter \texttt{All-Gather} in lockstep, so faster GPUs stall whenever peers advance at different speeds. Following ODC's decoupled gather design~\citep{wan2026odc}, \sys places shards in symmetric GPU memory~\citep{nvidia2025nccl227} so each GPU issues one-sided reads directly. Once model loading completes, \sys allocates one contiguous symmetric memory region on each GPU without separate staging buffers, copies that GPU's $1/W$ backbone shards into that local region once, and redirects parameter storage pointers in place. This in-place redirection adds zero extra memory footprint and exposes local shards directly to peer reads throughout training. During layer $i$'s execution, each GPU prefetches all remote shards of layer $i+1$ on a background communication stream without interrupting target peers. As analyzed in TIDE~\citep{wang2026tide}, gathering sharded FSDP2 layers exposes two kernel overheads. First, native parameter storage splits each layer into $M$ separate tensors on each GPU, fragmenting transfers across peers. Second, overlapping layer $i+1$'s prefetch with layer $i$'s execution causes unconstrained communication kernels to contend with layer $i$'s GEMMs for GPU streaming multiprocessors (SMs). Moreover, asynchronous GPUs execute different layers simultaneously and cannot use synchronous multicast. \sys therefore packs shard offsets across $(W-1)$ peers and $M$ layer tensors into a cached descriptor table to launch a single one-sided gather kernel per layer. \sys also caps active communication thread blocks to keep SM contention on par with standard collectives (\S\ref{sec:eval_comm}).

\subsection{Asynchronous Host Optimizer}
\label{sec:dp_ledger}

\paragraph{Immediate gradient offload.}
In multi-LoRA training, each microbatch contributes only a partial gradient toward a session's global batch gradient. Retaining uncommitted gradients in GPU memory until the optimizer step would pin both memory and cache slots, blocking subsequent microbatches or evictions. After every backward pass, for each participating session $s$, GPU $r$ offloads that session's compact LoRA gradient into $G_{s,r}$, clears local gradient state, and \emph{immediately unpins that session's GPU cache slot}. This offload takes only a small fraction of combined forward and backward execution time (\S\ref{sec:eval_comm}). Because no uncommitted state remains tied to GPU $r$, the next microbatch of session $s$ can execute on \emph{whichever} idle GPU becomes available first. This stateless GPU execution structurally distinguishes \sys from designs such as ALTO~\citep{zuo2026alto} that bind each adapter's state to a single owning GPU.

\paragraph{Asynchronous CPU optimizer updates.}
In conventional training, gradient reduction and AdamW updates execute on the GPUs, forcing GPUs to pause forward and backward execution until the step finishes. In \sys, gradients from all GPUs already converge in host shared memory, and LoRA adapters are compact. For each session $s$, both gradient summation ($\sum_r G_{s,r}$) and the AdamW update therefore run \emph{entirely on the host CPU} on dedicated background threads~\citep{ren2021zerooffload}. Dedicated host threads likewise handle adapter initialization and checkpoint saves off the GPU path. Compute GPUs never pause for optimizer steps. After finishing a microbatch, each GPU offloads the resulting LoRA gradient and immediately starts the next ready batch while the CPU updates $\Theta_s$ in parallel. To prevent host memory bandwidth contention when multiple sessions finish steps simultaneously, the host bounds the optimizer pool to one or two concurrent worker threads (Appendix~\ref{app:tables}, Table~\ref{tab:app_optim}).

\subsection{Training Correctness and Step Boundaries}
\label{sec:dp_correctness}

\sys preserves exact forward and backward computation, gradient updates normalized by token count within each session, and synchronous convergence trajectories without synchronization across GPUs. To enforce exact step semantics across asynchronous GPUs and host threads, \sys maintains a FIFO task queue $\mathcal{Q}_s$ for each session $s$. Within $\mathcal{Q}_s$, each queued \emph{optimizer update acts as a step boundary for session $s$}:

\begin{itemize}[leftmargin=14pt, itemsep=2pt, topsep=2pt]
  \item \textbf{Ahead of the optimizer boundary (free concurrency and batch merging).} Every compute task positioned \emph{before} the first pending optimizer step in $\mathcal{Q}_s$ evaluates an unnormalized gradient summed over that task's tokens against the same adapter version $\nu_s$. At the optimizer boundary, the host normalizes the accumulated gradient once by the step's total supervised token count. Because gradient addition in host shared memory is associative and commutative, tasks ahead of the boundary can be merged into larger microbatches or executed across any GPUs in arbitrary order. Every valid schedule evaluates the same mathematical step gradient up to hardware summation order (Appendix~\ref{app:convergence}).
  \item \textbf{Across the optimizer boundary (strict step isolation).} An optimizer step (or adapter initialization or a checkpoint save) executes on the host CPU \emph{if and only if that operation reaches the head of $\mathcal{Q}_s$}. Each GPU $r$ marks a completed microbatch finished and removes it from $\mathcal{Q}_s$ only after offloading the corresponding LoRA gradients to $G_{s,r}$. Consequently, when an optimizer step reaches the head of $\mathcal{Q}_s$, GPUs have already finished every microbatch ahead of that boundary and offloaded all corresponding gradients. Any compute task queued \emph{after} that boundary belongs to step $\nu_s + 1$ and waits in $\mathcal{Q}_s$ until the CPU updates $\Theta_s$ and increments $\nu_s$. Tasks of step $\nu_s + 1$ therefore dispatch exclusively against the updated weights.
  \item \textbf{Zero blocking across sessions.} Because adapter states are disjoint across sessions, an optimizer boundary in $\mathcal{Q}_s$ gates only session $s$. Session $s$ may still be finishing its last microbatch ahead of that boundary or waiting for the CPU to update $\Theta_s$. Meanwhile, GPUs continue executing packed tasks from other active sessions.
\end{itemize}

\section{Online Multi-LoRA Scheduling}
\label{sec:controlplane}

Given ready tasks of varying lengths exposed by session queues (\S\ref{sec:dp_correctness}), the scheduler packs those tasks into multi-LoRA batches and assigns those batches across independently advancing GPUs. Pulling ready tasks greedily up to a fixed batch token limit causes severe load imbalance across GPUs. When the ready pool holds a moderate number of tasks, the first free GPU merges every available task into one batch and leaves peer GPUs idle (\S\ref{sec:eval_ablation}). \sys prevents starvation without barriers across GPUs by combining longest processing time first (LPT) dispatch into bounded GPU queues with tail batch stealing.

\subsection{Dispatch by Sequence Length and Work Stealing}
\label{sec:cp_scheduler}

Under continuous online arrivals with unknown future sequence lengths, \sys combines proactive dispatch with reactive tail migration across two scheduling phases (Figure~\ref{fig:scheduler} and Algorithm~\ref{alg:scheduler}). Phase~1 packs ready tasks in descending order of sequence length across bounded GPU queues. Phase~2 migrates unstarted tail batches whenever asynchronous execution or bursty arrivals leave a GPU idle. Four mechanisms govern this cycle:

\begin{figure}[!t]
  \centering
  \includegraphics[width=\textwidth]{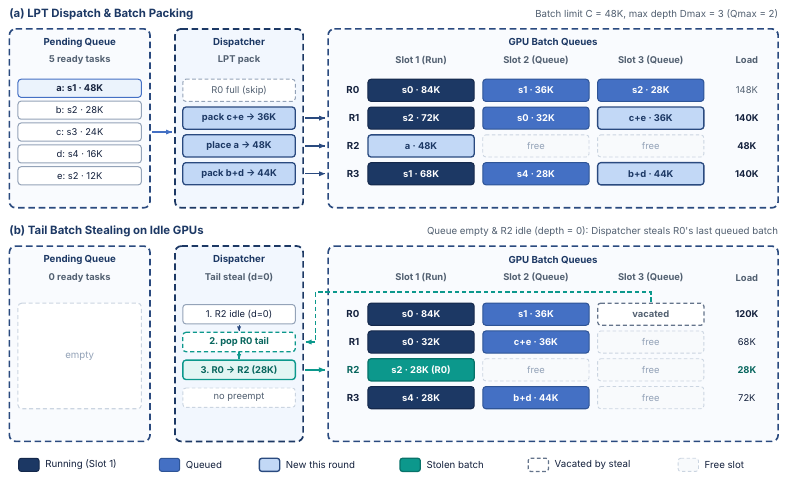}
  \caption{{\sffamily\bfseries Online multi-LoRA scheduling with bounded queue depth $D_{\max}$} (\texttt{R0}--\texttt{R3} denote GPUs $0$--$3$). {\sffamily\bfseries (a)} LPT dispatch ($C = 48\text{K}, D_{\max} = 3$) packs ready tasks into batches up to packing limit $C$ and enqueues those batches onto open GPU queues with the lowest total token load. {\sffamily\bfseries (b)} Tail stealing for idle GPUs reassigns a donor's tail queued batch (\texttt{R0 $\to$ R2}) without preempting running kernels.}
  \label{fig:scheduler}
\end{figure}

\begin{enumerate}[leftmargin=16pt, itemsep=3pt, topsep=3pt]
  \item \textbf{Bounded queue depth per GPU ($D_{\max}$).} Each GPU $r \in \{0,\dots,W-1\}$ holds at most $D_{\max}$ active and queued batches ($d_r \le D_{\max}$) across its executing slot and staging queue $\mathcal{S}_r$. Setting the staging capacity to $Q_{\max} = \max(1, D_{\max}-1)$ lets an idle GPU stage one batch even when $D_{\max}=1$. A dispatch cycle triggers only when at least one GPU has no active or queued batches ($\min_r d_r = 0$). While all GPUs are busy, the scheduler skips dispatch to avoid lock contention on host shared memory. Each triggered cycle scans only lightweight task metadata across ready queues and refills all GPUs $r$ with $d_r < D_{\max}$ and $|\mathcal{S}_r| < Q_{\max}$, keeping busy GPUs fed across batch boundaries (Figure~\ref{fig:scheduler}a).
  \item \textbf{Batch packing ordered by sequence length.} The scheduler scans active sessions ordered by the arrival time of each session's head task. For each session $s$, the scheduler collects all undispatched training tasks ahead of the next step boundary (optimizer step, initialization, or checkpoint) into a candidate set $\mathcal{U}$. Within each packing round, the scheduler initializes an empty batch $B_r = \emptyset$ ($L_r = 0$) under packing limit $C$ for each open GPU $r \in \mathcal{R}$. It then sorts tasks $u \in \mathcal{U}$ by descending token length $\ell(u)$, breaking ties by session head arrival order. Visiting long sequences first, the scheduler places each feasible task into an open batch $B_r$ and fills remaining capacity $C - L_r$ with shorter tasks (Figure~\ref{fig:scheduler}a); an empty batch ($B_r = \emptyset$) also admits a single sequence with $\ell(u) > C$. Once each populated batch $B_r$ is enqueued onto $\mathcal{S}_r$, the scheduler marks every task $u \in B_r$ as dispatched in its session's queue $\mathcal{Q}_s$. Subsequent rounds form new batches from $\mathcal{U}$ until $\mathcal{U} = \emptyset$ or every GPU $r$ reaches its depth bound ($d_r = D_{\max}$ or $|\mathcal{S}_r| = Q_{\max}$).

  \item \textbf{GPU selection by total token load.} For each open GPU $r \in \mathcal{R}$, let $E_r$ denote the committed token load across its executing and queued batches. When the scheduler places candidate task $u \in \mathcal{U}$, an open GPU $r$ belongs to the feasible set $\mathcal{F}$ if adding $u$ respects packing limit $C$ ($L_r = 0 \vee L_r + \ell(u) \le C$) and fits within the $M_{\text{gpu}}$ GPU cache slots ($|\text{sessions}(B_r \cup \{u\})| \le M_{\text{gpu}}$). Among feasible GPUs, the scheduler selects $r^* = \arg\min_{r \in \mathcal{F}} (E_r + L_r)$ with the lowest combined token load, breaking ties by the smallest GPU index $r$. Fetching a compact LoRA adapter from host shared memory on a cache miss or version bump takes only a small fraction of combined forward and backward execution time (\S\ref{sec:eval_comm}, Table~\ref{tab:app_dataplane}). Prioritizing load balance therefore far outweighs preserving adapter cache affinity.
  \item \textbf{Stealing queued batches for idle GPUs.} Suppose GPU $r$ remains idle ($d_r = 0$) after dispatch while at least one donor GPU $v$ holds queued work ($|\mathcal{S}_v| \ge 1$ and $d_v \ge 2$). The scheduler selects the donor $v^*$ with the largest queued token load $\ell(\mathcal{S}_v)$, pops the tail batch from $\mathcal{S}_{v^*}$, and then pushes that batch onto $\mathcal{S}_r$ (Figure~\ref{fig:scheduler}b). Donor $v^*$ retains active work, running kernels are never interrupted, and exact token conservation holds.
\end{enumerate}

\begin{algorithm}[!ht]
\caption{Online Dispatch by Sequence Length and Tail Work Stealing}
\label{alg:scheduler}
\small
\begin{algorithmic}[1]
\Statex \textbf{Input:} GPUs $[W] = \{0,\dots,W{-}1\}$; packing limit $C$; cache slots $M_{\text{gpu}}$; bounds $D_{\max}$, $Q_{\max} = \max(1, D_{\max}{-}1)$.
\Statex \textbf{State:} Session queues $\{\mathcal{Q}_s\}$; GPU queues $\{\mathcal{S}_r\}$, depths $\{d_r\}$, loads $\{E_r\}$; $\ell(B){=}\!\sum_{u\in B}\ell(u)$, $\ell(\mathcal{S}_v){=}\!\sum_{B\in \mathcal{S}_v}\ell(B)$.
\vspace{2pt}\hrule\vspace{3pt}
\If{$\min_{r \in [W]} d_r > 0$} \Return \EndIf
\vspace{2pt}
\Statex \textcolor{mlSlate}{\emph{$\triangleright$ Phase 1: LPT batch packing}}
\State $\mathcal{U} \gets \text{ReadyTasks}(\{\mathcal{Q}_s\})$
\While{$\mathcal{U} \neq \emptyset$}
  \State $\mathcal{R} \gets \{\, r \in [W] : d_r < D_{\max} \;\wedge\; |\mathcal{S}_r| < Q_{\max} \,\}$
  \If{$\mathcal{R} = \emptyset$} \textbf{break} \EndIf
  \State $B_r \gets \emptyset,\; L_r \gets 0$ for all $r \in \mathcal{R}$
  \For{$u$ in $\text{SortDesc}(\mathcal{U}, \ell)$}
    \State $\mathcal{F} \gets \{\, r \in \mathcal{R} : (L_r = 0 \lor L_r + \ell(u) \le C) \;\wedge\; |\text{sessions}(B_r \cup \{u\})| \le M_{\text{gpu}} \,\}$
    \If{$\mathcal{F} \neq \emptyset$}
      \State $r^* \gets \arg\min_{r \in \mathcal{F}} (E_r + L_r)$
      \State $B_{r^*} \gets B_{r^*} \cup \{u\}$;\quad $L_{r^*} \gets L_{r^*} + \ell(u)$;\quad $\mathcal{U} \gets \mathcal{U} \setminus \{u\}$
    \EndIf
  \EndFor
  \If{$B_r = \emptyset$ for all $r \in \mathcal{R}$} \textbf{break} \EndIf
  \For{$r \in \mathcal{R}$ with $B_r \neq \emptyset$}
    \State $\text{PushTail}(\mathcal{S}_r, B_r)$;\quad $\text{MarkDispatched}(\{\mathcal{Q}_s\}, B_r)$;\quad $d_r \gets d_r + 1$;\quad $E_r \gets E_r + L_r$
  \EndFor
\EndWhile
\vspace{2pt}
\Statex \textcolor{mlSlate}{\emph{$\triangleright$ Phase 2: Tail work stealing}}
\While{$\exists\, r \in [W] \text{ with } d_r = 0 \;\wedge\; (\mathcal{V} \gets \{\, v \in [W] : |\mathcal{S}_v| \ge 1,\, d_v \ge 2 \,\}) \neq \emptyset$}
  \State $v^* \gets \arg\max_{v \in \mathcal{V}} \ell(\mathcal{S}_v)$;\quad $B \gets \text{PopTail}(\mathcal{S}_{v^*})$;\quad $\text{PushTail}(\mathcal{S}_r, B)$
  \State $d_{v^*} \gets d_{v^*} - 1,\; d_r \gets d_r + 1$;\quad $E_{v^*} \gets E_{v^*} - \ell(B),\; E_r \gets E_r + \ell(B)$
\EndWhile
\end{algorithmic}
\end{algorithm}

\subsection{Sequence Packing Across Sessions}
\label{sec:cp_tradeoffs}

\sys concatenates tokens from multiple sessions into a single flat microbatch sequence without padding. Cumulative sequence boundaries isolate attention within each individual sample, while all packed tokens share dense backbone projections across the batch. In every hidden layer, indexed multi-LoRA kernels route each token to its session's cached adapter among the $M_{\text{gpu}}$ GPU cache slots. The output head then groups tokens by session for fused vocabulary projection and cross-entropy loss calculation. During backpropagation, differentiating the unnormalized loss sum produces an independent LoRA gradient for each participating session $s$ in the microbatch. For each participating session $s$, GPU $r$ then offloads that session's gradient into $G_{s,r}$ and records its supervised token count in host shared memory (\S\ref{sec:dp_correctness}).

\section{Evaluation}
\label{sec:eval}

All experiments run on a single server with eight NVIDIA H20 GPUs connected over NVLink. We evaluate \textbf{\qwensmall}~\citep{qwen35_2026} and \textbf{\qwen}~\citep{qwen38_2026} across $S$ concurrent sessions, where each training request submits $K$ sequence samples toward a session's optimizer step. Across all runs, we shard the frozen backbone evenly across all $W$ GPUs, enable activation checkpointing, and apply LoRA (rank $r=32$, unless swept) to linear projection modules. Unless ablated, \sys bounds GPU queue depth at $D_{\max}=3$ and runs at most two concurrent host optimizer threads. For each workload, we report end-to-end cluster \emph{throughput} (total processed tokens divided by makespan), \emph{job completion time} (JCT, elapsed time until a session finishes its submitted work), \emph{active GPU utilization} (mean GPU share of makespan spent executing batches), and execution phase breakdowns.

We compare \sys against four baseline families. First, an optimized synchronous \textbf{FSDP2}~\citep{zhao2023fsdp} baseline runs on the same execution stack, reaching $1.08\times$--$1.63\times$ the throughput of stock PyTorch FSDP2 with PEFT at $K=W$. Within this family, \textbf{Packed FSDP2} adds \sys's LPT batch packing across sessions and asynchronous host optimizer while keeping layer collectives. Second, \textbf{ODC}~\citep{wan2026odc} adapted to LoRA replaces layer collectives with one-sided gathers while synchronizing GPUs at every session step (\textbf{ODC Step}) or across concurrent sessions at round boundaries (\textbf{ODC Epoch}). We also evaluate \textbf{ODC (LoRA UB)}, an idealized offline baseline that merges consecutive requests per step ahead of time. Third, \textbf{LoRAFusion}~\citep{zhu2026lorafusion} executes multi-LoRA training under pipeline parallelism with offline MILP scheduling and fused Triton kernels. Fourth, to isolate rank-local adapter ownership as in ALTO~\citep{zuo2026alto} without framework differences, we implement \textbf{Static Binding} on our shared engine (\S\ref{sec:eval_case}). Workloads cover SFT corpora with varying sequence lengths ($L_{\max} = 16\text{K}$ to $128\text{K}$), LoRAFusion's Mixed summarization benchmark, and bursty online arrival streams. Appendix~\ref{app:convergence} verifies bitwise initial loss parity and matching convergence trajectories over $60$ optimizer steps (Pearson correlation of $0.99993$).

\subsection{One-Sided Gather and Offload}
\label{sec:eval_comm}

\begin{figure}[!ht]
  \centering
  \includegraphics[width=\textwidth]{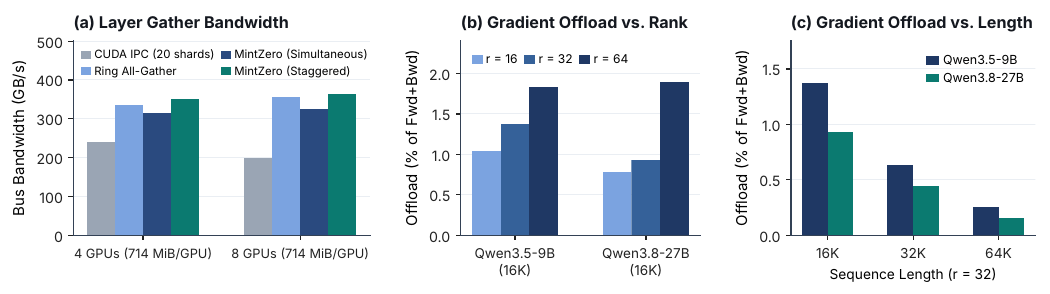}
  \caption{{\sffamily\bfseries Data plane microbenchmarks across $4$ and $8$ GPUs.} {\sffamily\bfseries (a)} Layer gather bus bandwidth ($714\text{ MiB}$ per GPU, $20$ shards). {\sffamily\bfseries (b)} LoRA gradient offload share of combined forward and backward time across LoRA ranks $r \in \{16, 32, 64\}$ at $16\text{K}$ ($4$ GPUs). {\sffamily\bfseries (c)} LoRA gradient offload share across sequence lengths $16\text{K}$--$64\text{K}$ at LoRA rank $r{=}32$ ($4$ GPUs).}
  \label{fig:comm_microbench}
\end{figure}

\paragraph{One-sided gather microbenchmark.}
We first benchmark our fused one-sided gather (\S\ref{sec:dp_gather}) on layer parameter groups of $714\text{ MiB}$ per GPU ($20$ parameter shards per GPU) across $4$ and $8$ GPUs, copying local shards so all primitives transfer identical byte volumes (Figure~\ref{fig:comm_microbench}a). When all GPUs pull simultaneously, issuing separate CUDA IPC reads across $20$ individual parameter shards reaches only $240.1\text{ GB/s}$ on $4$ GPUs and $197.8\text{ GB/s}$ on $8$ GPUs. Preserving native parameter tensor layouts without extra staging buffers, \sys's fused one-sided gather raises simultaneous pull bandwidth to $313.8$--$324.4\text{ GB/s}$. When overlapped with eight consecutive MLP GEMMs ($41.2$--$41.5\text{ ms}$), separate IPC reads require $45.5$--$59.2\text{ ms}$ of gather time ($1.9\times$--$2.6\times$ \sys's fused gather time). When asynchronous GPUs pull at staggered instants, direct one-sided reads avoid both simultaneous peer link contention and multihop ring forwarding. Staggered reads reach \textbf{351.1--364.8~GB/s}, exceeding synchronous Ring \texttt{All-Gather} ($336.5$--$355.6\text{ GB/s}$) by $2.6\%$--$4.4\%$, while concurrent GEMM slowdown matches Ring \texttt{All-Gather} ($1.064\times$ vs.\ $1.060\times$ on $4$ GPUs; $1.116\times$ vs.\ $1.118\times$ on $8$ GPUs).

\paragraph{Gradient offload across LoRA ranks and sequence lengths.}
We next measure LoRA gradient offload overhead across LoRA ranks $r \in \{16, 32, 64\}$ ($180\text{ MB}$ to $1{,}842\text{ MB}$ of adapter gradients) and sequence lengths up to $128\text{K}$ (Figure~\ref{fig:comm_microbench}b--c and Table~\ref{tab:app_dataplane}). Even at the shortest $16\text{K}$ sequence length where forward and backward compute is briefest (Figure~\ref{fig:comm_microbench}b), offloading gradients to host shared memory takes only $1.04\%$--$1.84\%$ of combined forward and backward time on \qwensmall and $0.79\%$--$1.90\%$ on \qwen across $r \in \{16, 32, 64\}$. Adapter gradient volume is independent of sequence length, so longer sequences amortize this fixed offload cost (Figure~\ref{fig:comm_microbench}c). At LoRA rank $r=32$, scaling sequence length across $16\text{K}$, $32\text{K}$, and $64\text{K}$ lowers the offload share from $1.37\%$ to $0.63\%$ and $0.25\%$ on \qwensmall, and from $0.93\%$ to $0.44\%$ and $0.16\%$ on \qwen (reaching \textbf{0.09\%} at $128\text{K}$). Across all configurations, asynchronous host optimization simultaneously removes $0.32$--$1.66\text{ s}$ of GPU gradient reduction and AdamW updates ($0.39$--$1.21\text{ s}$ at $r=32$) from the GPU critical path.

\begin{table}[!ht]
  \centering
  \caption{End-to-end throughput (tok/s) and exposed communication time in the forward pass (ms) for a single session on uniform sequence batches ($S=1$ session, $K=W$ samples per request across $W$ GPUs, LoRA rank $r=32$).}
  \label{tab:uniform_dataplane}
  \scriptsize
  \setlength{\tabcolsep}{0pt}
  \renewcommand{\arraystretch}{1.05}
  \begin{tabular*}{\textwidth}{@{\extracolsep{\fill}} l c c r r c r r c @{}}
    \toprule
    & & & \multicolumn{3}{c}{{\bfseries End-to-End Throughput (tok/s)}} & \multicolumn{3}{c}{{\bfseries Exposed Communication (ms)}} \\
    \cmidrule(lr){4-6} \cmidrule(lr){7-9}
    {\bfseries Model} & {\bfseries GPUs ($\bm{W}$)} & {\bfseries Seq.\ Len.} & {\bfseries FSDP2} & {\bfseries \sys} & {\bfseries Speedup} & {\bfseries FSDP2} & {\bfseries \sys} & {\bfseries Reduction} \\
    \midrule
    \qwensmall & 4 & $16\text{K}$ &  6,679.0 & {\bfseries  6,852.4} & {\bfseries 1.03$\bm{\times}$} &  63.2 & {\bfseries  43.2} & $31.7\%$ \\
               & 8 & $16\text{K}$ & 12,054.6 & {\bfseries 12,656.0} & {\bfseries 1.05$\bm{\times}$} &  80.0 & {\bfseries  46.0} & $42.5\%$ \\
               & 8 & $64\text{K}$ & 11,455.0 & {\bfseries 12,055.6} & {\bfseries 1.05$\bm{\times}$} & 181.9 & {\bfseries  47.4} & {\bfseries 73.9\%} \\
    \midrule
    \qwen      & 4 & $16\text{K}$ &  2,261.2 & {\bfseries  2,274.8} & {\bfseries 1.01$\bm{\times}$} & 199.3 & {\bfseries 140.7} & $29.4\%$ \\
               & 8 & $16\text{K}$ &  4,263.8 & {\bfseries  4,455.8} & {\bfseries 1.05$\bm{\times}$} & 286.1 & {\bfseries 234.9} & $17.9\%$ \\
               & 8 & $64\text{K}$ &  3,921.9 & {\bfseries  4,029.0} & {\bfseries 1.03$\bm{\times}$} & 634.1 & {\bfseries 234.7} & {\bfseries 63.0\%} \\
    \bottomrule
  \end{tabular*}
\end{table}

\paragraph{Uniform batch throughput and exposed communication time.}
To verify that replacing collectives and offloading LoRA gradients incur zero end-to-end penalty without sequence skew, we run a single session with identical sequence lengths across all GPUs ($S=1, K=W$; Table~\ref{tab:uniform_dataplane} and Table~\ref{tab:app_dataplane}). Across \qwensmall and \qwen on $4$ and $8$ GPUs ($16\text{K}$--$64\text{K}$ tokens), \sys reaches \textbf{1.01$\bm{\times}$--1.06$\bm{\times}$} the throughput of synchronous FSDP2 ($1.06\times$ at $32\text{K}$ on $8$ GPUs). Lightweight entry hooks placed before each layer's weight gather and forward pass measure exposed communication time on the compute stream (Table~\ref{tab:uniform_dataplane}, right). In \sys, exposed communication time reflects only reads of the first layer before computation begins and local view setup with zero peer waiting. Exposed communication time therefore stays flat from $16\text{K}$ to $64\text{K}$ at $W{=}8$ ($46.0 \to 47.4\text{ ms}$ on \qwensmall; $234.9 \to 234.7\text{ ms}$ on \qwen) and from $16\text{K}$ to $128\text{K}$ on \qwen at $W{=}4$ ($140.7 \to 144.4\text{ ms}$). In FSDP2, cumulative collective barrier jitter across decoder layers inflates exposed communication time to $2.2\times$--$3.3\times$ its $16\text{K}$ duration across the same three settings ($80.0 \to 181.9\text{ ms}$, $286.1 \to 634.1\text{ ms}$, and $199.3 \to 658.6\text{ ms}$). At $64\text{K}$--$128\text{K}$, \sys reduces exposed communication time in the forward pass by \textbf{63.0\%--78.1\%} relative to FSDP2.

\subsection{End-to-End Multi-LoRA Throughput}
\label{sec:eval_odc}

\begin{table}[!t]
  \centering
  \caption{End-to-end cluster throughput (tok/s) and mean session completion time speedup ({\sffamily\bfseries JCT Ratio}: FSDP2 mean JCT divided by \sys mean JCT) against synchronous FSDP2 at LoRA rank $r=32$, $L_{\max}=64\text{K}$ ($W$: GPUs, $S$: concurrent sessions, $K$: samples per request).}
  \label{tab:e1_odc}
  \scriptsize
  \setlength{\tabcolsep}{0pt}
  \renewcommand{\arraystretch}{1.06}
  \begin{tabular*}{\textwidth}{@{\extracolsep{\fill}} c c c r r c c r r c c @{}}
    \toprule
    & & & \multicolumn{4}{c}{{\bfseries \qwensmall}} & \multicolumn{4}{c}{{\bfseries \qwen}} \\
    \cmidrule(lr){4-7} \cmidrule(lr){8-11}
    {\bfseries $\bm{W}$} & {\bfseries $\bm{S}$} & {\bfseries $\bm{K}$} & {\bfseries FSDP2} & {\bfseries \sys} & {\bfseries Speedup} & {\bfseries JCT Ratio} & {\bfseries FSDP2} & {\bfseries \sys} & {\bfseries Speedup} & {\bfseries JCT Ratio} \\
    \midrule
    4 & 1  & 4 & 2,672 & {\bfseries  2,718} & {\bfseries 1.02$\bm{\times}$} & 1.02$\times$ &   902 & {\bfseries   903} & {\bfseries 1.00$\bm{\times}$} & 1.00$\times$ \\
    8 & 1  & 8 & 4,166 & {\bfseries  4,239} & {\bfseries 1.02$\bm{\times}$} & 1.02$\times$ & 1,271 & {\bfseries 1,296} & {\bfseries 1.02$\bm{\times}$} & 1.02$\times$ \\
    \midrule
    4 & 8  & 4 & 4,213 & {\bfseries  6,481} & {\bfseries 1.54$\bm{\times}$} & 1.40$\times$ & 1,435 & {\bfseries 2,169} & {\bfseries 1.51$\bm{\times}$} & 1.19$\times$ \\
    4 & 16 & 4 & 4,183 & {\bfseries  6,810} & {\bfseries 1.63$\bm{\times}$} & 1.26$\times$ & 1,327 & {\bfseries 2,156} & {\bfseries 1.62$\bm{\times}$} & 0.94$\times$ \\
    8 & 8  & 8 & 7,212 & {\bfseries 12,193} & {\bfseries 1.69$\bm{\times}$} & 1.31$\times$ & 2,439 & {\bfseries 4,342} & {\bfseries 1.78$\bm{\times}$} & 1.38$\times$ \\
    8 & 16 & 8 & 6,975 & {\bfseries 13,235} & {\bfseries 1.90$\bm{\times}$} & 1.47$\times$ & 2,349 & {\bfseries 4,350} & {\bfseries 1.85$\bm{\times}$} & 0.95$\times$ \\
    \midrule
    4 & 8  & 2 & 2,421 & {\bfseries  5,710} & {\bfseries 2.36$\bm{\times}$} & 2.54$\times$ &   802 & {\bfseries 1,885} & {\bfseries 2.35$\bm{\times}$} & 2.08$\times$ \\
    4 & 16 & 2 & 2,287 & {\bfseries  6,279} & {\bfseries 2.75$\bm{\times}$} & 2.21$\times$ &   725 & {\bfseries 1,990} & {\bfseries 2.74$\bm{\times}$} & 2.04$\times$ \\
    4 & 32 & 2 & 2,322 & {\bfseries  6,744} & {\bfseries 2.90$\bm{\times}$} & 2.40$\times$ &   762 & {\bfseries 2,073} & {\bfseries 2.72$\bm{\times}$} & 1.98$\times$ \\
    8 & 8  & 4 & 3,997 & {\bfseries 11,098} & {\bfseries 2.78$\bm{\times}$} & 2.73$\times$ & 1,374 & {\bfseries 3,623} & {\bfseries 2.64$\bm{\times}$} & 2.56$\times$ \\
    8 & 8  & 2 & 2,331 & {\bfseries  6,353} & {\bfseries 2.73$\bm{\times}$} & 4.50$\times$ &   767 & {\bfseries 1,974} & {\bfseries 2.57$\bm{\times}$} & 3.70$\times$ \\
    8 & 16 & 2 & 2,208 & {\bfseries 10,909} & {\bfseries 4.94$\bm{\times}$} & {\bfseries 4.89$\bm{\times}$} &   735 & {\bfseries 3,709} & {\bfseries 5.04$\bm{\times}$} & {\bfseries 4.71$\bm{\times}$} \\
    8 & 32 & 2 & 2,187 & {\bfseries 12,194} & {\bfseries 5.58$\bm{\times}$} & 4.55$\times$ &   703 & {\bfseries 3,462} & {\bfseries 4.93$\bm{\times}$} & 3.68$\times$ \\
    \bottomrule
  \end{tabular*}
\end{table}

\paragraph{Scaling against synchronous FSDP2.}
Table~\ref{tab:e1_odc} evaluates \sys across model sizes, GPU counts $W$, concurrent sessions $S$, and request sizes $K$ (full concurrency and sequence length sweeps and stock PyTorch FSDP2 validation in Table~\ref{tab:app_e1_full}). FSDP2 executes one session request at a time across all $W$ GPUs via Ring \texttt{All-Gather} at every layer and \texttt{All-Reduce} at step boundaries. A preallocated adapter pool in GPU memory enables this baseline to reach $1.08\times$--$1.63\times$ the throughput of stock PyTorch FSDP2 with PEFT at $K=W$. When running a single session on skewed sequence lengths ($S=1$), \sys matches FSDP2 at $K=W$ ($1.00\times$--$1.02\times$; up to $1.04\times$ at $K=2$). When each request contains one sample per GPU ($K=W$), eliminating layer barriers and overlapping CPU updates raise speedup at $S=16$ to $1.62\times$--$1.63\times$ on $4$ GPUs and \textbf{1.85$\bm{\times}$--1.90$\bm{\times}$} on $8$ GPUs ($1.88\times$--$2.51\times$ over stock PyTorch FSDP2 at $S=8$). Doubling $W$ from $4$ to $8$ GPUs at $S=16, K=W$ scales \sys's throughput linearly by $1.94\times$--$2.02\times$ ($1.88\times$--$2.02\times$ for $S \ge 8$). When all $16$ sessions submit simultaneously at $t=0$ ($K=W$), sequential FSDP2 finishes early queued sessions one by one (yielding a mean JCT near half its makespan, hence the $0.94\times$--$0.95\times$ mean JCT ratio on \qwen). By advancing all $16$ sessions concurrently, \sys reduces $95$th percentile session completion time and overall makespan by a factor of $1.62\times$--$1.90\times$ across both models.

\begin{table}[!t]
  \centering
  \caption{Concurrent multi-LoRA comparisons across distributed training paradigms at LoRA rank $r=32$ ($W$: GPUs, $S$: concurrent sessions, $K$: samples per request; separate benchmark suites use distinct request counts per session). {\sffamily\bfseries (a)} Collective wave isolation against {\sffamily\bfseries Packed FSDP2} ($L_{\max}=64\text{K}$). {\sffamily\bfseries (b)} Step and epoch barrier isolation against {\sffamily\bfseries ODC Step} (overlapping host optimization across consecutive sessions) and {\sffamily\bfseries ODC Epoch} (synchronizing sessions at each round boundary; $L_{\max}=64\text{K}$, $4$ requests across $2$ steps per session on \qwensmall, $2$ requests in $1$ step on \qwen). {\sffamily\bfseries (c)} Pipeline parallelism comparison against {\sffamily\bfseries LoRAFusion} on \qwen (max sequence length $\text{cap}=4{,}096$, Mixed summarization).}
  \label{tab:e2e_paradigms}
  \scriptsize
  \setlength{\tabcolsep}{0pt}
  \renewcommand{\arraystretch}{1.04}
  \begin{tabular*}{\textwidth}{@{\extracolsep{\fill}} l c c c r r c @{}}
    \toprule
    \multicolumn{7}{c}{{\bfseries (a) Collective Wave Isolation Against Packed FSDP2 ($L_{\max}=64\text{K}$)}} \\
    \midrule
    {\bfseries Model} & {\bfseries $\bm{W}$} & {\bfseries $\bm{S}$} & {\bfseries $\bm{K}$} & {\bfseries Packed FSDP2 (tok/s)} & {\bfseries \sys (tok/s)} & {\bfseries Speedup} \\
    \midrule
    \qwensmall & 4 & 8  & 4 &  6,571.5 & {\bfseries  6,823.8} & {\bfseries 1.04$\bm{\times}$} ($+3.8\%$) \\
               & 4 & 8  & 2 &  5,825.9 & {\bfseries  6,264.7} & {\bfseries 1.08$\bm{\times}$} ($+7.5\%$) \\
               & 8 & 8  & 8 & 12,679.7 & {\bfseries 13,278.7} & {\bfseries 1.05$\bm{\times}$} ($+4.7\%$) \\
               & 8 & 16 & 2 &  8,603.8 & {\bfseries 12,449.3} & {\bfseries 1.45$\bm{\times}$} ({\bfseries +44.7\%}) \\
    \qwen      & 4 & 8  & 4 &  2,146.7 & {\bfseries  2,238.8} & {\bfseries 1.04$\bm{\times}$} ($+4.3\%$) \\
               & 4 & 8  & 2 &  1,924.9 & {\bfseries  2,135.3} & {\bfseries 1.11$\bm{\times}$} ($+10.9\%$) \\
    \bottomrule
  \end{tabular*}

  \vspace{4pt}
  \begin{tabular*}{\textwidth}{@{\extracolsep{\fill}} l c c c r r r c c @{}}
    \toprule
    \multicolumn{9}{c}{{\bfseries (b) Step and Epoch Barrier Isolation Against ODC on LoRA ($L_{\max}=64\text{K}$, Overlapped Host Optimizer)}} \\
    \midrule
    & & & & \multicolumn{3}{c}{{\bfseries Throughput (tok/s)}} & \multicolumn{2}{c}{{\bfseries Speedup over Baseline}} \\
    \cmidrule(lr){5-7} \cmidrule(lr){8-9}
    {\bfseries Model} & {\bfseries $\bm{W}$} & {\bfseries $\bm{S}$} & {\bfseries $\bm{K}$} & {\bfseries ODC Step} & {\bfseries ODC Epoch} & {\bfseries \sys} & {\bfseries ODC Step} & {\bfseries ODC Epoch} \\
    \midrule
    \qwensmall & 4 & 8 & 4 &  6,419.9 &  6,262.3 & {\bfseries  6,970.9} & {\bfseries 1.09$\bm{\times}$} ($+8.6\%$)  & {\bfseries 1.11$\bm{\times}$} ($+11.3\%$) \\
               & 4 & 8 & 2 &  4,606.0 &  5,859.9 & {\bfseries  6,417.7} & {\bfseries 1.39$\bm{\times}$} ($+39.3\%$) & {\bfseries 1.10$\bm{\times}$} ($+9.5\%$) \\
               & 8 & 8 & 8 & 11,793.5 & 12,635.9 & {\bfseries 13,740.0} & {\bfseries 1.17$\bm{\times}$} ($+16.5\%$) & {\bfseries 1.09$\bm{\times}$} ($+8.7\%$) \\
    \qwen      & 4 & 8 & 4 &  2,025.7 &  2,000.5 & {\bfseries  2,181.9} & {\bfseries 1.08$\bm{\times}$} ($+7.7\%$)  & {\bfseries 1.09$\bm{\times}$} ($+9.1\%$) \\
               & 8 & 8 & 8 &  4,033.0 & {\bfseries  4,397.2} &  4,342.6 & {\bfseries 1.08$\bm{\times}$} ($+7.7\%$)  & 0.99$\times$ ($-1.2\%$) \\
    \bottomrule
  \end{tabular*}

  \vspace{4pt}
  \begin{tabular*}{\textwidth}{@{\extracolsep{\fill}} c c c c r r r r c @{}}
    \toprule
    \multicolumn{9}{c}{{\bfseries (c) Pipeline Parallelism Comparison Against LoRAFusion on \qwen ($\text{cap}=4{,}096$)}} \\
    \midrule
    & & \multicolumn{2}{c}{{\bfseries Optimizer Steps}} & \multicolumn{2}{c}{{\bfseries Total Time (s)}} & \multicolumn{2}{c}{{\bfseries Throughput (tok/s)}} & \\
    \cmidrule(lr){3-4} \cmidrule(lr){5-6} \cmidrule(lr){7-8}
    {\bfseries GPUs ($\bm{W}$)} & {\bfseries Adapters ($\bm{S}$)} & {\bfseries LoRAFusion} & {\bfseries \sys} & {\bfseries LoRAFusion} & {\bfseries \sys} & {\bfseries LoRAFusion} & {\bfseries \sys} & {\bfseries Speedup} \\
    \midrule
    4 & 4 & $100$ & $100$ & 1,244.4 & {\bfseries 965.8} & 1,377.8 & {\bfseries 1,775.2} & {\bfseries 1.29$\bm{\times}$} ($+28.8\%$) \\
    8 & 4 & $100$ & $100$ &   679.9 & {\bfseries 573.0} & 2,521.9 & {\bfseries 2,992.3} & {\bfseries 1.19$\bm{\times}$} ($+18.7\%$) \\
    8 & 8 &  $96$ & $104$ &   693.6 & {\bfseries 550.6} & 2,562.0 & {\bfseries 3,114.1} & {\bfseries 1.22$\bm{\times}$} ($+21.5\%$) \\
    \bottomrule
  \end{tabular*}
\end{table}

When requests contain fewer samples than GPUs ($K<W$), FSDP2 leaves $W{-}K$ ranks without distinct samples while still running collectives across all $W$ GPUs. Under this workload regime, \sys packs samples across sessions to reach speedups of up to \textbf{5.58$\bm{\times}$} on \qwensmall and up to $5.04\times$ on \qwen ($4.44\times$--$4.62\times$ over stock PyTorch FSDP2 at $S=16$). Packing across sessions also reduces mean session completion time by a factor of up to $4.89\times$ ($4.71\times$ on \qwen) and sustains $2.13\times$--$2.51\times$ throughput speedups across $L_{\max}=16\text{K}$--$128\text{K}$ at $W=4, S=8, K=2$. To isolate the cost of synchronous collective waves from batching and host optimization, we evaluate \textbf{Packed FSDP2} (Table~\ref{tab:e2e_paradigms}a), which equips synchronous FSDP2 with \sys's LPT batch packing across sessions and asynchronous host optimizer. Even with identical multi-LoRA batching and asynchronous host updates, Packed FSDP2's collective waves stall faster GPUs behind the longest packed batch in each wave. \sys outperforms Packed FSDP2 by \textbf{1.04$\bm{\times}$--1.45$\bm{\times}$} ($+3.8\%$ to $+4.7\%$ at $K=W$, $+7.5\%$ to $+10.9\%$ on $4$ GPUs at $K=2$, and \textbf{+44.7\%} at $12{,}449$ vs.\ $8{,}604\text{ tok/s}$ on $8$ GPUs with \qwensmall at $S=16, K=2$).

\paragraph{Eliminating step and epoch barriers beyond ODC.}
We next evaluate the impact of retaining ODC's synchronization barriers under LoRA workloads (Table~\ref{tab:e2e_paradigms}b and Table~\ref{tab:app_odc}). First, we run official ODC CUDA IPC with PEFT LoRA on \qwensmall ($4$ GPUs, LoRA rank $r=32$, with empirically calibrated microbatch load balancing; Table~\ref{tab:app_odc}a). On uniform $16\text{K}$ sequences, ODC matches FSDP2 ($1.002\times$, $7{,}991$ vs.\ $7{,}973\text{ tok/s}$). With $4$ microbatches per GPU per step under skewed lengths, ODC reaches $1.182\times$--$1.399\times$ speedups while leaving $0.76$--$1.64\text{ s}$ of maximum tail wait ($3.3\%$--$4.7\%$ cluster barrier idle time). When a session submits $1$ microbatch per GPU per step ($[16\text{K}/32\text{K}, 4\text{K}, 4\text{K}, 4\text{K}]$), fast GPUs experience maximum waits of $6.23\text{ s}$ and $16.08\text{ s}$ at the minibatch barrier ($56.9\%$--$66.8\%$ cluster barrier idle time). These barrier stalls collapse ODC's speedup to $1.0005\times$ on \qwensmall and $1.001\times$--$1.005\times$ on \qwentiny~\citep{qwen3_2025} ($61.8\%$--$70.5\%$ barrier idle time). Second, we evaluate ODC on our shared execution stack (Table~\ref{tab:e2e_paradigms}b). \textbf{ODC Step} overlaps host optimizer updates across consecutive sessions while retaining step barriers within each session. Across all five configurations, \sys outperforms ODC Step by \textbf{1.08$\bm{\times}$--1.39$\bm{\times}$}: gains reach $+39.3\%$ at $K=2$ on \qwensmall across $4$ GPUs, $+16.5\%$ at $K=8$ on \qwensmall across $8$ GPUs, $+8.6\%$ at $K=4$ on \qwensmall across $4$ GPUs, and $+7.7\%$ on \qwen across $4$ and $8$ GPUs. \textbf{ODC Epoch} packs microbatches across sessions within each round and drains pending optimizer updates before the next epoch. Across all three \qwensmall runs ($4$ requests across $2$ steps per session) and on \qwen across $4$ GPUs ($2$ requests in $1$ step), \sys outperforms ODC Epoch by \textbf{1.09$\bm{\times}$--1.11$\bm{\times}$} ($+8.7\%$ to $+11.3\%$). On \qwen across $8$ GPUs ($2$ rounds in $1$ step), each round already exposes $64$ samples ($8$ per GPU) across all $8$ sessions, giving LPT ample granularity to balance all GPUs so both systems reach parity ($4{,}343$ vs.\ $4{,}397\text{ tok/s}$). \sys also outperforms the idealized offline upper bound \textbf{ODC (LoRA UB)} (which merges two requests per step offline; Table~\ref{tab:app_odc}b) by $+14.5\%$ to $+21.1\%$ at $S=8, K=W$ ($+11.1\%$ at $K=2$ and $+1.0\%$ to $+5.4\%$ at $4$ microbatches per GPU).

\paragraph{Comparison with pipeline parallelism.}
\label{sec:eval_lorafusion}
We evaluate \sys against \textbf{LoRAFusion}~\citep{zhu2026lorafusion} on \qwen (LoRA rank $r=32$) using LoRAFusion's Mixed summarization benchmark ($1{,}600$ samples, $1.71\text{M}$ dataset tokens across XSum, CNN/DailyMail, and WikiSum; Table~\ref{tab:e2e_paradigms}c). As detailed in Table~\ref{tab:app_lorafusion}, both systems use LoRAFusion's short sequence budget ($\text{cap}=4{,}096$, global batch size $16$) and identical target linear layers. LoRAFusion runs precomputed offline MILP schedules (solver time excluded) and fused Triton multi-LoRA kernels ($23{,}300$ calls at $8$ GPUs and $8$ adapters). With $8$ adapters ($200$ samples per adapter), LoRAFusion's offline MILP grouping schedules $1{,}776{,}928$ packed tokens across $96$ global steps to satisfy its minimum microbatch stage balancing constraint, whereas \sys dispatches the exact $1{,}714{,}516$ dataset tokens online across $104$ session steps ($8 \times \lceil 200/16 \rceil$). We divide each system's processed tokens by its run duration. Without advance knowledge of future requests, \sys dispatches arriving requests online and outperforms LoRAFusion across all settings. With $4$ adapters, \sys achieves \textbf{1.29$\bm{\times}$} the throughput of LoRAFusion on $4$ GPUs ($1{,}775$ vs.\ $1{,}378\text{ tok/s}$) and \textbf{1.19$\bm{\times}$} on $8$ GPUs ($2{,}992$ vs.\ $2{,}522\text{ tok/s}$); with $8$ adapters on $8$ GPUs, \sys reaches \textbf{1.22$\bm{\times}$} the throughput ($3{,}114$ vs.\ $2{,}562\text{ tok/s}$) and a $1.26\times$ makespan speedup. Asynchronous sharded data parallelism across GPUs avoids pipeline step flushes and eliminates final stage bottlenecks from vocabulary projection and cross-entropy loss~\citep{yeung2025vocabpp,zhu2026lorafusion}. Raising adapter concurrency from $4$ to $8$ on $8$ GPUs further widens \sys's lead from $1.19\times$ to $1.22\times$.

\subsection{Online Scheduler Breakdown}
\label{sec:eval_ablation}

\begin{figure}[!ht]
  \centering
  \includegraphics[width=0.72\textwidth]{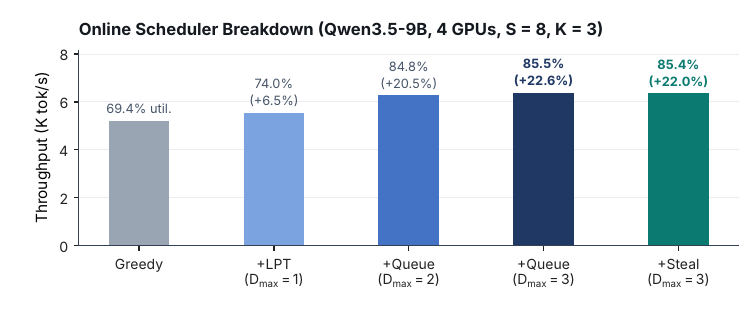}
  \caption{{\sffamily\bfseries Stepwise online scheduler breakdown on \qwensmall} ($4$ GPUs, LoRA rank $r{=}32$, $S{=}8$, $K{=}3$, $L_{\max}{=}64\text{K}$, $1.58\text{M}$ tokens; active GPU utilization and throughput gain over greedy pulling shown above bars).}
  \label{fig:scheduler_ablation}
\end{figure}

We ablate each scheduler mechanism on \qwensmall while holding the asynchronous data plane fixed ($4$ GPUs, $S=8$, $K=3$, $L_{\max}=64\text{K}$, $1.58\text{M}$ tokens; Figure~\ref{fig:scheduler_ablation}). Under greedy pulling, the first free GPU absorbs available tasks and leaves peer GPUs short of packable work. Cluster throughput reaches $5{,}211\text{ tok/s}$ at $69.4\%$ active GPU utilization. LPT dispatch ($D_{\max}=1$) orders ready tasks by descending length and raises throughput to $5{,}550\text{ tok/s}$ ($+6.5\%$, $74.0\%$ utilization). Bounded queue buffering raises throughput to $6{,}279\text{ tok/s}$ ($+20.5\%$, $84.8\%$ utilization) at $D_{\max}=2$ and \textbf{6,387~tok/s (+22.6\%)} at $D_{\max}=3$ ($85.5\%$ utilization). Finally, tail work stealing sustains $6{,}357\text{ tok/s}$ ($+22.0\%$, $85.4\%$ utilization, $2$ steals) on this steady workload while migrating queued batches during burst transitions (\S\ref{sec:eval_case}).

\subsection{Execution under Bursty Arrivals}
\label{sec:eval_case}

\begin{figure}[!ht]
  \centering
  \includegraphics[width=\textwidth]{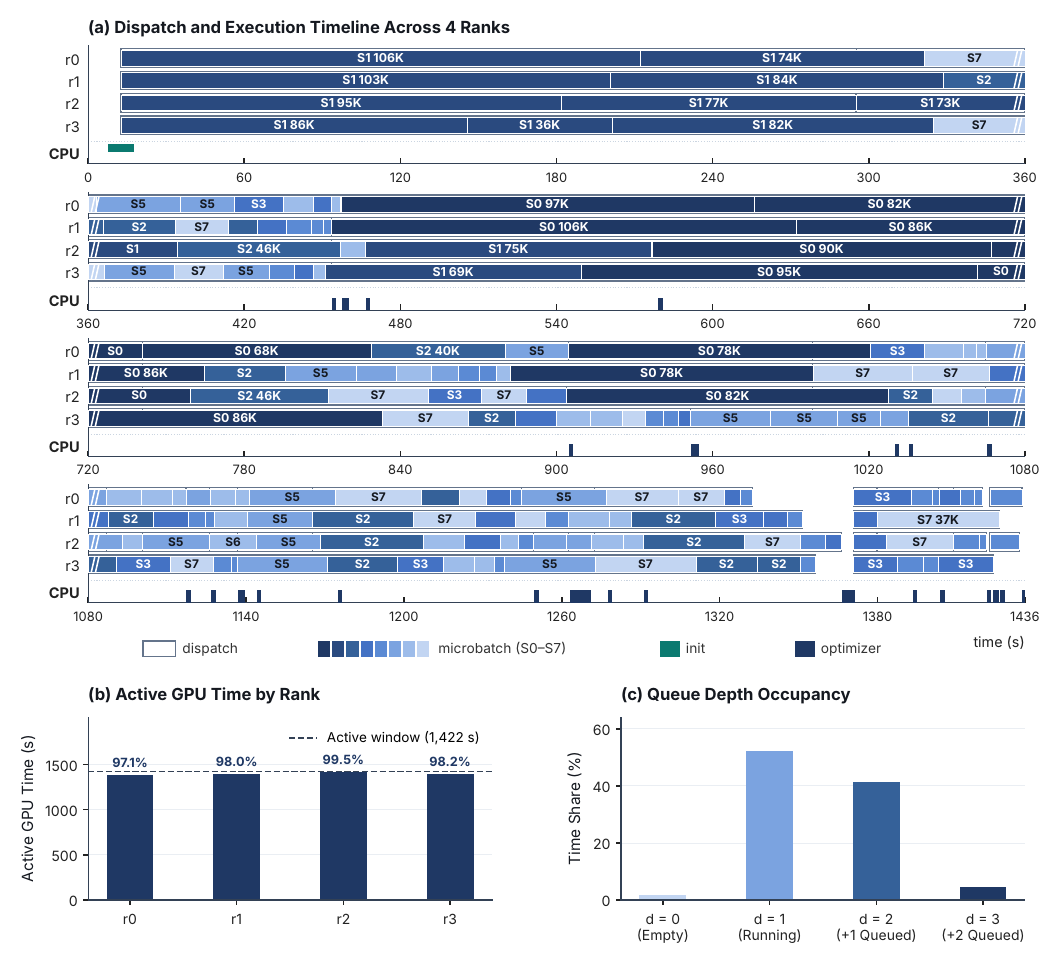}
  \caption{{\sffamily\bfseries Execution trace under bursty online arrivals across $4$ GPUs on \qwen (LoRA rank $r{=}32$, $4.21\text{M}$ tokens).} {\sffamily\bfseries (a)} Dispatch and execution timeline folded into four bands across GPUs \texttt{r0}--\texttt{r3} and host CPU threads ($8$ initializations and $41$ optimizer steps; packed batches show proportional session segments). {\sffamily\bfseries (b)} Active GPU time on each GPU over the $1{,}422\text{ s}$ active window. {\sffamily\bfseries (c)} Aggregate queue depth occupancy across GPUs.}
  \label{fig:online_trace_case}
\end{figure}

We stress \sys under bursty online arrivals on $4$ GPUs with \qwen over a $23.7\text{ min}$ trace across $8$ concurrent sessions totaling $4.21\text{M}$ tokens (Figure~\ref{fig:online_trace_case}). The workload interleaves six continuous streaming sessions (\texttt{S2}--\texttt{S7}) with two sudden bursts of roughly $1\text{M}$ tokens each, submitted by \texttt{S1} at $t=0$ and by \texttt{S0} at $t=300\text{ s}$. Without global schedule planning, \sys scatters burst sequences across all four GPUs on the next dispatch cycle and packs ready chunks across sessions up to $99.6\%$ of batch token capacity. Meanwhile, host CPU threads execute $41$ optimizer updates asynchronously alongside GPU computation (Figure~\ref{fig:online_trace_case}a). During burst transitions, tail work stealing migrates $7$ queued batches to GPUs that finish early without preempting running kernels. Across the $1{,}422\text{ s}$ active window, active GPU utilization averages \textbf{98.2\%} and ranges from $97.1\%$ to $99.5\%$ across GPUs (Figure~\ref{fig:online_trace_case}b). Averaged across GPUs, device queues also sustain depth $d_r \ge 2$ for \textbf{46.2\%} of the active window (Figure~\ref{fig:online_trace_case}c).

To evaluate rank-local adapter ownership as in ALTO~\citep{zuo2026alto} under bursty arrivals, we implement \textbf{Static Binding} on our shared execution engine across $4$ GPUs (Table~\ref{tab:app_alto_burst}). Each run multiplexes $S=8$ sessions mixing six steady streams with two heavy bursts, totaling $2.28\text{M}$ tokens on \qwensmall and $1.49\text{M}$ tokens on \qwen. Each session $s$ is statically bound by cyclic assignment ($s \bmod W$) to a single owning GPU with dispatch across GPUs and tail stealing disabled. Within each GPU, the local scheduler still packs ready tasks from colocated sessions by LPT up to limit $C$ and executes indexed multi-LoRA kernels. Static Binding also uses \sys's one-sided reads of sharded base weights and asynchronous host optimizer to eliminate FSDP \texttt{All-Gather} stalls. This favorable upper bound isolates the scheduling cost of static GPU binding. Under bursty arrivals, cyclic binding traps the two heavy bursts on two GPUs while peer GPUs drain their steady streams and sit idle. Mean GPU utilization drops to $56.6\%$ on \qwensmall ($4{,}211\text{ tok/s}$) and $55.6\%$ on \qwen ($1{,}328\text{ tok/s}$). Decoupling adapters from fixed GPUs without stealing raises throughput to $6{,}908\text{ tok/s}$ ($1.64\times$, $92.8\%$ utilization) and $2{,}130\text{ tok/s}$ ($1.60\times$, $89.3\%$ utilization). Adding tail work stealing in \sys lifts utilization to \textbf{94.5\%} on \qwensmall and \textbf{91.3\%} on \qwen ($+37.9$ and $+35.7$ percentage points over Static Binding), reaching \textbf{1.67$\bm{\times}$} ($7{,}022\text{ tok/s}$) and \textbf{1.63$\bm{\times}$} ($2{,}171\text{ tok/s}$) the throughput of Static Binding. Dynamic dispatch with tail stealing also reduces maximum session completion time by a factor of \textbf{1.73$\bm{\times}$} ($526.7 \to 304.9\text{ s}$ and $1{,}123.9 \to 647.8\text{ s}$), while tail stealing alone lowers mean session completion time by an additional $6.9\%$ on \qwensmall and $10.1\%$ on \qwen.
\FloatBarrier

\section{Related Work}
\label{sec:related}

\paragraph{Multi-LoRA serving and cluster scheduling.}
Orca~\citep{yu2022orca}, vLLM~\citep{kwon2023vllm}, and Alibaba PAI's Llumnix~\citep{sun2024llumnix} established dynamic online scheduling for LLM inference through continuous batching at each iteration, PagedAttention, and live request migration. These serving engines build on earlier shared GPU cluster schedulers such as AntMan~\citep{xiao2020antman} and Themis~\citep{mahajan2020themis}. For serving multiple adapters, PetS~\citep{zhou2022pets}, Punica~\citep{chen2024punica}, S-LoRA~\citep{sheng2024slora}, and dLoRA~\citep{wu2024dlora} introduced coordinated PEFT batching across tasks, segmented multi-LoRA GEMMs, unified paging, and dynamic adapter orchestration. Extending beyond pure serving, FlexLLM~\citep{oliaro2026flexllm}, Symbiosis~\citep{gupta2025symbiosis}, and Loquetier~\citep{zhang2025loquetier} schedule inference and fine-tuning concurrently. Inference engines execute forward passes over frozen weights and manage request KV caches. By contrast, distributed multi-LoRA training in \sys must save or recompute forward activations for backpropagation~\citep{dao2022flashattention}, accumulate gradients across microbatches within each step, and maintain isolated optimizer states for each session.

\paragraph{Fine-tuning services and post-training frameworks.}
Post-training workflows for foundation models~\citep{touvron2023llama,qwen3_2025,guo2025deepseekr1} increasingly center on continuous alignment and RL~\citep{ouyang2022instructgpt} using PEFT methods~\citep{houlsby2019adapter,li2021prefix,hu2022lora,zhang2023adalora,dettmers2023qlora,liu2024dora} and lightweight toolkits such as HuggingFace PEFT~\citep{mangrulkar2022peft}, LlamaFactory~\citep{zheng2024llamafactory}, and Alibaba's SWIFT~\citep{zhao2025swift}. These methods and toolkits underpin managed LoRA fine-tuning services including Alibaba Cloud Model Studio and PAI~\citep{alibabacloud2026bailian,alibabapai2025quickstart}, Volcano Engine Ark~\citep{volcengine2026arklora}, Baidu Qianfan~\citep{baidu2026qianfanlora}, Tencent Cloud TI-ONE~\citep{tencent2026tionelora}, SiliconFlow~\citep{siliconflow2025lora}, Fireworks AI~\citep{fireworks2024finetuning}, Together AI~\citep{together2024finetuning}, OpenAI~\citep{openai2024finetuning}, Predibase~\citep{zhao2024loraland}, and MinT~\citep{mint2026}. In contrast, general distributed training and post-training systems synchronize a single job across GPUs via Megatron-LM~\citep{shoeybi2019megatron,narayanan2021megatron}, DeepSpeed ZeRO~\citep{rajbhandari2020zero}, PyTorch FSDP~\citep{zhao2023fsdp}, or Alpa~\citep{zheng2022alpa}; representative frameworks include MegaScale~\citep{jiang2024megascale}, HybridFlow~\citep{sheng2025hybridflow}, PAI-ChatLearn~\citep{alibaba2025chatlearn}, ROLL~\citep{alibaba2025roll}, EasyDistill~\citep{wang2025easydistill}, OpenRLHF~\citep{hu2024openrlhf}, and NeMo-Aligner~\citep{shen2024nemoaligner}. Recent asynchronous RL systems such as AReaL~\citep{fu2025areal} and Laminar~\citep{sheng2025laminar} decouple rollout generation from learner updates, yet distributed learners in both systems still retain synchronous collectives. MARLaaS~\citep{yu2026marlaas} shares a base model across concurrent LoRA RL tasks by serializing policy updates through a training engine that executes one task at a time. \sys eliminates collectives across GPUs inside the multi-LoRA training engine itself.

\paragraph{Distributed multi-LoRA training.}
Sequence packing methods~\citep{krell2021packing,kundu2024packing,yao2025hbpack,wang2025wlbllm} reduce padding waste within synchronous jobs, whereas online arrivals still expose stragglers across GPUs~\citep{lin2025stragglers}. Multi-LoRA engines based on pipeline parallelism, such as mLoRA~\citep{ye2025mlora} and LoRAFusion~\citep{zhu2026lorafusion}, build on GPipe~\citep{huang2019gpipe}, PipeDream~\citep{narayanan2019pipedream}, and Zero Bubble schedules~\citep{qi2024zerobubble}. Beyond pure pipeline parallelism, LobRA~\citep{lin2025lobra} routes jobs across heterogeneous DP/TP/PP replicas, and related schedulers price concurrent multi-LoRA tasks online~\citep{zheng2024icpp_multilora}. PLoRA~\citep{yan2026plora}, tLoRA~\citep{li2026tlora}, and MuxTune~\citep{xue2026muxtune} multiplex adapters through packed TP/FSDP execution, elastic shared supermodels, and spatiotemporal hybrid parallelism. All of these systems retain synchronous collectives within each parallel group. Among systems based on data parallelism, ALTO~\citep{zuo2026alto} is most closely related to \sys and avoids LoRA gradient \texttt{All-Reduce} via rank-local adapter placement and grouped GEMMs. At the same time, ALTO retains synchronous FSDP \texttt{All-Gather} over sharded base weights at every layer. Although ALTO rebalances surviving hyperparameter trials across ranks upon early termination, each active adapter remains bound to a single GPU rank during step execution, stranding bursty arrivals on overloaded ranks (\S\ref{sec:eval_case}).

\paragraph{Sharded data parallelism and one-sided communication.}
Distributed training evolved from parameter server architectures~\citep{dean2012distbelief,li2014ps,jiang2020byteps} to collective ring/tree primitives~\citep{sergeev2018horovod,li2020pytorchdist}, sharded state partitioning in ZeRO~\citep{rajbhandari2020zero} and PyTorch FSDP~\citep{zhao2023fsdp}, and host optimizer offloading in ZeRO-Offload~\citep{ren2021zerooffload}. Recent communication runtimes use symmetric GPU memory~\citep{nvidia2025nccl227}, overlap compute and communication via compiler schedules in Triton-Distributed~\citep{zheng2025tritondist}, run collectives on copy engines in TIDE~\citep{wang2026tide}, and decouple parameter layout from updates in SS-HSDP~\citep{xiang2026sshsdp}. ODC~\citep{wan2026odc} directly inspires our data plane by replacing FSDP layer collectives with point-to-point parameter server reads and balancing microbatches within each minibatch when post-training all model parameters. Because all ranks update shared backbone weights, ODC retains a synchronization barrier after every minibatch. \sys combines a fused one-sided gather kernel with multi-LoRA batching across sessions and host gradient reduction over independent adapters to eliminate barriers across GPUs completely.

\section{Discussion and Conclusion}
\label{sec:conclusion}

\subsection{Future Directions}
\label{sec:future}

We highlight two directions for extending \sys:

\begin{enumerate}[leftmargin=16pt, itemsep=3pt, topsep=3pt]
  \item \textbf{Scaling across multiple machines.} At cluster scale, a session router can assign jobs to independent \sys pools on each server with zero collectives between machines. To extend a single shared pool across multiple machines, \sys can combine one-sided RDMA reads of sharded base weights with a host adapter store partitioned by session.
  \item \textbf{Scheduling around optimizer step boundaries.} Our current scheduler packs ready tasks by sequence length and GPU token load without tracking each session's pending optimizer boundary. Figure~\ref{fig:online_trace_case}a ($t = 1{,}273$--$1{,}371\text{ s}$) illustrates this case in the bursty trace of \S\ref{sec:eval_case}. At $t = 1{,}273\text{ s}$, the scheduler enqueues a packed batch on \texttt{r2} behind an active batch from session \texttt{S6}. That queued batch bundles the final microbatches before an optimizer step for all four remaining sessions (\texttt{S2}, \texttt{S7}, \texttt{S4}, and \texttt{S3}), and no new requests arrive afterward. GPU \texttt{r2} starts that bundled batch at $t = 1{,}291\text{ s}$ ($d_2 = 1, |\mathcal{S}_2| = 0$, so tail stealing cannot move it) and runs until $t = 1{,}366\text{ s}$. Meanwhile, \texttt{r0}, \texttt{r1}, and \texttt{r3} finish between $t = 1{,}332\text{ s}$ and $t = 1{,}357\text{ s}$ with no runnable tasks left. Those three peers wait idle while \texttt{r2} finishes the bundled batch. All four GPUs then remain idle ($d_r = 0$ in Figure~\ref{fig:online_trace_case}a) until the host completes those optimizer steps. Steering the final microbatches of a step onto the earliest available GPUs and staggering optimizer steps across sessions can unlock subsequent tasks sooner and prevent such stalls.
\end{enumerate}

\subsection{Conclusion}
\label{sec:summary}

Training multiple LoRA adapters over a shared model requires no synchronization across GPUs because the pretrained backbone stays frozen and compact tenant adapters remain mutually independent. \sys combines direct one-sided reads of sharded base weights with host gradient reduction across disjoint GPU buffers, immediate GPU slot unpinning, and asynchronous CPU optimization on dedicated host threads. On the control plane, \sys dispatches work ordered by sequence length and steals tail batches across bounded GPU queues. Together, these mechanisms turn individual GPUs into a decoupled, asynchronous execution pool without collectives across GPUs during training. On \qwensmall and \qwen, when running a single session, \sys reaches $1.00\times$--$1.06\times$ the throughput of FSDP2, incurring zero degradation on standalone session requests. Across concurrent multi-LoRA workloads, \sys achieves speedups of up to $5.58\times$ over FSDP2 and $1.04\times$--$1.45\times$ over FSDP2 equipped with multi-LoRA batching and asynchronous host optimization. By eliminating the remaining barrier at each optimizer step, \sys reaches $1.08\times$--$1.39\times$ the concurrent throughput of ODC adapted to LoRA with overlapped host optimization. Under online arrivals, \sys achieves $1.19\times$--$1.29\times$ speedups over LoRAFusion, outperforms static GPU binding by $1.63\times$--$1.67\times$ under bursty traffic, and sustains $98.2\%$ active GPU utilization.

\bibliographystyle{plainnat}
\bibliography{references}

\begin{thebibliography}{83}
\providecommand{\natexlab}[1]{#1}
\providecommand{\url}[1]{\texttt{#1}}
\expandafter\ifx\csname urlstyle\endcsname\relax
  \providecommand{\doi}[1]{doi: #1}\else
  \providecommand{\doi}{doi: \begingroup \urlstyle{rm}\Url}\fi

\bibitem[{Alibaba Cloud Model Studio}(2026)]{alibabacloud2026bailian}
{Alibaba Cloud Model Studio}.
\newblock {Alibaba Cloud Model Studio (Bailian)}: Efficient {LoRA} fine-tuning
  ({SFT-LoRA} and {DPO-LoRA}).
\newblock
  \url{https://www.alibabacloud.com/help/en/model-studio/model-training-on-console},
  2026.

\bibitem[{Alibaba Cloud PAI}(2025{\natexlab{a}})]{alibaba2025chatlearn}
{Alibaba Cloud PAI}.
\newblock {PAI-ChatLearn}: A flexible and efficient reinforcement learning
  framework for large language models.
\newblock Alibaba Cloud Platform for AI (PAI),
  \url{https://github.com/alibaba/ChatLearn}, 2025{\natexlab{a}}.

\bibitem[{Alibaba Cloud PAI}(2025{\natexlab{b}})]{alibabapai2025quickstart}
{Alibaba Cloud PAI}.
\newblock {Alibaba Cloud PAI Model Gallery}: {LoRA} and {QLoRA} fine-tuning for
  large language models.
\newblock
  \url{https://www.alibabacloud.com/help/en/pai/model-deployment-and-training},
  2025{\natexlab{b}}.

\bibitem[{Alibaba ROLL Contributors}(2025)]{alibaba2025roll}
{Alibaba ROLL Contributors}.
\newblock {ROLL}: Reinforcement learning optimization for large-scale learning.
\newblock \url{https://github.com/alibaba/ROLL}, 2025.

\bibitem[{Baidu Intelligent Cloud}(2026)]{baidu2026qianfanlora}
{Baidu Intelligent Cloud}.
\newblock {Baidu Intelligent Cloud Qianfan}: {LoRA} parameter-efficient
  fine-tuning service.
\newblock \url{https://cloud.baidu.com/doc/qianfan/s/Omh4su62o}, 2026.

\bibitem[Chen et~al.(2024)Chen, Ye, Wu, Zhuo, Ceze, and
  Krishnamurthy]{chen2024punica}
Lequn Chen, Zihao Ye, Yongji Wu, Danyang Zhuo, Luis Ceze, and Arvind
  Krishnamurthy.
\newblock {Punica}: Multi-tenant {LoRA} serving.
\newblock In \emph{Proceedings of Machine Learning and Systems (MLSys)},
  volume~6, pages 1--13, 2024.

\bibitem[Dao et~al.(2022)Dao, Fu, Ermon, Rudra, and
  R{\'e}]{dao2022flashattention}
Tri Dao, Daniel~Y. Fu, Stefano Ermon, Atri Rudra, and Christopher R{\'e}.
\newblock {FlashAttention}: Fast and memory-efficient exact attention with
  {IO}-awareness.
\newblock In \emph{Advances in Neural Information Processing Systems
  (NeurIPS)}, volume~35, pages 16344--16359, 2022.

\bibitem[Dean et~al.(2012)Dean, Corrado, Monga, Chen, Devin, Mao, Ranzato,
  Senior, Tucker, Yang, Le, and Ng]{dean2012distbelief}
Jeffrey Dean, Greg Corrado, Rajat Monga, Kai Chen, Matthieu Devin, Mark Mao,
  Marc'Aurelio Ranzato, Andrew Senior, Paul Tucker, Ke~Yang, Quoc~V. Le, and
  Andrew~Y. Ng.
\newblock Large scale distributed deep networks.
\newblock In \emph{Advances in Neural Information Processing Systems
  (NeurIPS)}, volume~25, pages 1223--1231, 2012.

\bibitem[{DeepSeek-AI}(2025)]{guo2025deepseekr1}
{DeepSeek-AI}.
\newblock {DeepSeek-R1}: Incentivizing reasoning capability in {LLMs} via
  reinforcement learning.
\newblock \emph{arXiv preprint arXiv:2501.12948}, 2025.

\bibitem[Dettmers et~al.(2023)Dettmers, Pagnoni, Holtzman, and
  Zettlemoyer]{dettmers2023qlora}
Tim Dettmers, Artidoro Pagnoni, Ari Holtzman, and Luke Zettlemoyer.
\newblock {QLoRA}: Efficient finetuning of quantized {LLMs}.
\newblock In \emph{Advances in Neural Information Processing Systems
  (NeurIPS)}, volume~36, pages 10088--10115, 2023.

\bibitem[{Fireworks AI}(2024)]{fireworks2024finetuning}
{Fireworks AI}.
\newblock Fireworks {AI} multi-{LoRA} fine-tuning service.
\newblock \url{https://docs.fireworks.ai/fine-tuning/fine-tuning-models}, 2024.

\bibitem[Fu et~al.(2025)Fu, Gao, Shen, Zhu, Mei, He, Xu, Wei, Mei, Wang, Yang,
  Yuan, and Wu]{fu2025areal}
Wei Fu, Jiaxuan Gao, Xujie Shen, Chen Zhu, Zhiyu Mei, Chuyi He, Shusheng Xu,
  Guo Wei, Jun Mei, Jiashu Wang, Tongkai Yang, Binhang Yuan, and Yi~Wu.
\newblock {AReaL}: A large-scale asynchronous reinforcement learning system for
  language reasoning.
\newblock In \emph{Advances in Neural Information Processing Systems
  (NeurIPS)}, volume~38, 2025.

\bibitem[Gupta et~al.(2025)Gupta, Deshpande, Janssen, and
  Sundararaman]{gupta2025symbiosis}
Saransh Gupta, Umesh Deshpande, Travis Janssen, and Swaminathan Sundararaman.
\newblock {Symbiosis}: Multi-adapter inference and fine-tuning.
\newblock In \emph{Proceedings of the ACM Symposium on Cloud Computing (SoCC)},
  pages 776--789, 2025.

\bibitem[Houlsby et~al.(2019)Houlsby, Giurgiu, Jastrzebski, Morrone,
  De~Laroussilhe, Gesmundo, Attariyan, and Gelly]{houlsby2019adapter}
Neil Houlsby, Andrei Giurgiu, Stanislaw Jastrzebski, Bruna Morrone, Quentin
  De~Laroussilhe, Andrea Gesmundo, Mona Attariyan, and Sylvain Gelly.
\newblock Parameter-efficient transfer learning for {NLP}.
\newblock In \emph{Proceedings of the 36th International Conference on Machine
  Learning (ICML)}, pages 2790--2799, 2019.

\bibitem[Hu et~al.(2022)Hu, Shen, Wallis, Allen-Zhu, Li, Wang, Wang, and
  Chen]{hu2022lora}
Edward~J. Hu, Yelong Shen, Phillip Wallis, Zeyuan Allen-Zhu, Yuanzhi Li, Shean
  Wang, Lu~Wang, and Weizhu Chen.
\newblock {LoRA}: Low-rank adaptation of large language models.
\newblock In \emph{International Conference on Learning Representations
  (ICLR)}, 2022.

\bibitem[Hu et~al.(2025)Hu, Wu, Shen, Liu, Wang, Jiang, Wang, Chen, Chen, Fang,
  {Xianyu}, Cao, Xu, and Liu]{hu2024openrlhf}
Jian Hu, Xibin Wu, Wei Shen, Jason~Klein Liu, Weixun Wang, Songlin Jiang,
  Haoran Wang, Hao Chen, Bin Chen, Wenkai Fang, {Xianyu}, Yu~Cao, Haotian Xu,
  and Yiming Liu.
\newblock {OpenRLHF}: A {Ray}-based easy-to-use, scalable and high-performance
  {RLHF} framework.
\newblock In \emph{Proceedings of the Conference on Empirical Methods in
  Natural Language Processing: System Demonstrations (EMNLP)}, pages 656--666,
  2025.

\bibitem[Huang et~al.(2019)Huang, Cheng, Bapna, Firat, Chen, Chen, Lee, Ngiam,
  Le, Wu, and Chen]{huang2019gpipe}
Yanping Huang, Youlong Cheng, Ankur Bapna, Orhan Firat, Dehao Chen, Mia Chen,
  HyoukJoong Lee, Jiquan Ngiam, Quoc~V. Le, Yonghui Wu, and Zhifeng Chen.
\newblock {GPipe}: Efficient training of giant neural networks using pipeline
  parallelism.
\newblock In \emph{Advances in Neural Information Processing Systems
  (NeurIPS)}, volume~32, pages 103--112, 2019.

\bibitem[Jiang et~al.(2020)Jiang, Zhu, Lan, Yi, Cui, and Guo]{jiang2020byteps}
Yimin Jiang, Yibo Zhu, Chang Lan, Bairen Yi, Yong Cui, and Chuanxiong Guo.
\newblock A unified architecture for accelerating distributed {DNN} training in
  heterogeneous {GPU/CPU} clusters.
\newblock In \emph{Proceedings of the 14th USENIX Symposium on Operating
  Systems Design and Implementation (OSDI)}, pages 463--479, 2020.

\bibitem[Jiang et~al.(2024)Jiang, Lin, Zhong, Huang, Chen, Zhang, Peng, Li,
  Xie, Nong, Jia, He, Chen, Bai, Hou, Yan, Zhou, Sheng, Jiang, Xu, Wei, Zhang,
  Nie, Zou, Zhao, Xiang, Liu, Li, Jia, Ye, Jin, and Liu]{jiang2024megascale}
Ziheng Jiang, Haibin Lin, Yinmin Zhong, Qi~Huang, Yangrui Chen, Zhi Zhang,
  Yanghua Peng, Xiang Li, Cong Xie, Shibiao Nong, Yulu Jia, Sun He, Hongmin
  Chen, Zhihao Bai, Qi~Hou, Shipeng Yan, Ding Zhou, Yiyao Sheng, Zhuo Jiang,
  Haohan Xu, Haoran Wei, Zhang Zhang, Pengfei Nie, Leqi Zou, Sida Zhao, Liang
  Xiang, Zherui Liu, Zhe Li, Xiaoying Jia, Jianxi Ye, Xin Jin, and Xin Liu.
\newblock {MegaScale}: Scaling large language model training to more than
  10,000 {GPUs}.
\newblock In \emph{Proceedings of the 21st USENIX Symposium on Networked
  Systems Design and Implementation (NSDI)}, pages 745--760, 2024.

\bibitem[Krell et~al.(2021)Krell, Kosec, Perez, and
  Fitzgibbon]{krell2021packing}
Mario~Michael Krell, Matej Kosec, Sergio~P. Perez, and Andrew Fitzgibbon.
\newblock Efficient sequence packing without cross-contamination: Accelerating
  large language models without impacting performance.
\newblock \emph{arXiv preprint arXiv:2107.02027}, 2021.

\bibitem[Kundu et~al.(2024)Kundu, Lee, Wynter, Ganti, and
  Mishra]{kundu2024packing}
Achintya Kundu, Rhui~Dih Lee, Laura Wynter, Raghu~Kiran Ganti, and Mayank
  Mishra.
\newblock Enhancing training efficiency using packing with {FlashAttention}.
\newblock \emph{arXiv preprint arXiv:2407.09105}, 2024.

\bibitem[Kwon et~al.(2023)Kwon, Li, Zhuang, Sheng, Zheng, Yu, Gonzalez, Zhang,
  and Stoica]{kwon2023vllm}
Woosuk Kwon, Zhuohan Li, Siyuan Zhuang, Ying Sheng, Lianmin Zheng, Cody~Hao Yu,
  Joseph~E. Gonzalez, Hao Zhang, and Ion Stoica.
\newblock Efficient memory management for large language model serving with
  {PagedAttention}.
\newblock In \emph{Proceedings of the 29th ACM Symposium on Operating Systems
  Principles (SOSP)}, pages 611--626, 2023.

\bibitem[Li et~al.(2026)Li, Saha, Kanodia, and Lai]{li2026tlora}
Kevin Li, Dibyadeep Saha, Avni Kanodia, and Fan Lai.
\newblock {tLoRA}: Efficient multi-{LoRA} training with elastic shared
  super-models.
\newblock \emph{arXiv preprint arXiv:2602.07263}, 2026.

\bibitem[Li et~al.(2014)Li, Andersen, Park, Smola, Ahmed, Josifovski, Long,
  Shekita, and Su]{li2014ps}
Mu~Li, David~G. Andersen, Jun~Woo Park, Alexander~J. Smola, Amr Ahmed, Vanja
  Josifovski, James Long, Eugene~J. Shekita, and Bor-Yiing Su.
\newblock Scaling distributed machine learning with the parameter server.
\newblock In \emph{Proceedings of the 11th USENIX Symposium on Operating
  Systems Design and Implementation (OSDI)}, pages 583--598, 2014.

\bibitem[Li et~al.(2020)Li, Zhao, Varma, Salpekar, Noordhuis, Li, Paszke,
  Smith, Vaughan, Damania, and Chintala]{li2020pytorchdist}
Shen Li, Yanli Zhao, Rohan Varma, Omkar Salpekar, Pieter Noordhuis, Teng Li,
  Adam Paszke, Jeff Smith, Brian Vaughan, Pritam Damania, and Soumith Chintala.
\newblock {PyTorch Distributed}: Experiences on accelerating data parallel
  training.
\newblock \emph{Proceedings of the VLDB Endowment (PVLDB)}, 13\penalty0
  (12):\penalty0 3005--3018, 2020.

\bibitem[Li and Liang(2021)]{li2021prefix}
Xiang~Lisa Li and Percy Liang.
\newblock Prefix-tuning: Optimizing continuous prompts for generation.
\newblock In \emph{Proceedings of the 59th Annual Meeting of the Association
  for Computational Linguistics (ACL)}, pages 4582--4597, 2021.

\bibitem[Lin et~al.(2025{\natexlab{a}})Lin, Jiang, Song, Zhao, Yu, Wang, Wang,
  Shi, Shi, Jia, Liu, Wang, Lin, Liu, Panda, and Li]{lin2025stragglers}
Jinkun Lin, Ziheng Jiang, Zuquan Song, Sida Zhao, Menghan Yu, Zhanghan Wang,
  Chenyuan Wang, Zuocheng Shi, Xiang Shi, Wei Jia, Zherui Liu, Shuguang Wang,
  Haibin Lin, Xin Liu, Aurojit Panda, and Jinyang Li.
\newblock Understanding stragglers in large model training using what-if
  analysis.
\newblock In \emph{Proceedings of the 19th USENIX Symposium on Operating
  Systems Design and Implementation (OSDI)}, pages 483--498,
  2025{\natexlab{a}}.

\bibitem[Lin et~al.(2025{\natexlab{b}})Lin, Fu, Li, Ge, Wang, Niu, Tu, and
  Cui]{lin2025lobra}
Sheng Lin, Fangcheng Fu, Haoyang Li, Hao Ge, Xuanyu Wang, Jiawen Niu, Yaofeng
  Tu, and Bin Cui.
\newblock {LobRA}: Multi-tenant fine-tuning over heterogeneous data.
\newblock \emph{Proceedings of the VLDB Endowment (PVLDB)}, 18\penalty0
  (8):\penalty0 2616--2625, 2025{\natexlab{b}}.

\bibitem[Liu et~al.(2024)Liu, Wang, Yin, Molchanov, Wang, Cheng, and
  Chen]{liu2024dora}
Shih-Yang Liu, Chien-Yi Wang, Hongxu Yin, Pavlo Molchanov, Yu-Chiang~Frank
  Wang, Kwang-Ting Cheng, and Min-Hung Chen.
\newblock {DoRA}: Weight-decomposed low-rank adaptation.
\newblock In \emph{Proceedings of the 41st International Conference on Machine
  Learning (ICML)}, 2024.

\bibitem[Mahajan et~al.(2020)Mahajan, Balasubramanian, Singhvi, Venkataraman,
  Akella, Phanishayee, and Chawla]{mahajan2020themis}
Kshiteej Mahajan, Arjun Balasubramanian, Arjun Singhvi, Shivaram Venkataraman,
  Aditya Akella, Amar Phanishayee, and Shuchi Chawla.
\newblock Themis: Fair and efficient {GPU} cluster scheduling.
\newblock In \emph{Proceedings of the 17th USENIX Symposium on Networked
  Systems Design and Implementation (NSDI)}, pages 289--304, 2020.

\bibitem[Mangrulkar et~al.(2022)Mangrulkar, Gugger, Debut, Belkada, Paul, and
  Bossan]{mangrulkar2022peft}
Sourab Mangrulkar, Sylvain Gugger, Lysandre Debut, Younes Belkada, Sayak Paul,
  and Benjamin Bossan.
\newblock {PEFT}: State-of-the-art parameter-efficient fine-tuning methods.
\newblock \url{https://github.com/huggingface/peft}, 2022.

\bibitem[{Mind Lab}(2026)]{mint2026}
{Mind Lab}.
\newblock {MinT}: Managed infrastructure for training and serving millions of
  {LLMs}.
\newblock \emph{arXiv preprint arXiv:2605.13779}, 2026.

\bibitem[Narayanan et~al.(2019)Narayanan, Harlap, Phanishayee, Seshadri,
  Devanur, Ganger, Gibbons, and Zaharia]{narayanan2019pipedream}
Deepak Narayanan, Aaron Harlap, Amar Phanishayee, Vivek Seshadri, Nikhil~R.
  Devanur, Gregory~R. Ganger, Phillip~B. Gibbons, and Matei Zaharia.
\newblock {PipeDream}: Generalized pipeline parallelism for {DNN} training.
\newblock In \emph{Proceedings of the 27th ACM Symposium on Operating Systems
  Principles (SOSP)}, pages 1--15, 2019.

\bibitem[Narayanan et~al.(2021)Narayanan, Shoeybi, Casper, LeGresley, Patwary,
  Korthikanti, Vainbrand, Kashinkunti, Bernauer, Catanzaro, Phanishayee, and
  Zaharia]{narayanan2021megatron}
Deepak Narayanan, Mohammad Shoeybi, Jared Casper, Patrick LeGresley, Mostofa
  Patwary, Vijay Korthikanti, Dmitri Vainbrand, Prethvi Kashinkunti, Julie
  Bernauer, Bryan Catanzaro, Amar Phanishayee, and Matei Zaharia.
\newblock Efficient large-scale language model training on {GPU} clusters using
  {Megatron-LM}.
\newblock In \emph{Proceedings of the International Conference for High
  Performance Computing, Networking, Storage and Analysis (SC)}, pages 1--14,
  2021.

\bibitem[{NVIDIA Corporation}(2025)]{nvidia2025nccl227}
{NVIDIA Corporation}.
\newblock Enabling fast inference and resilient training with {NCCL} 2.27.
\newblock NVIDIA Technical Blog,
  \url{https://developer.nvidia.com/blog/enabling-fast-inference-and-resilient-training-with-nccl-2-27/},
  2025.

\bibitem[Oliaro et~al.(2026)Oliaro, Miao, Cheng, Kada, Wu, Gao, Huang,
  Delacourt, Yang, Wang, Unger, and Jia]{oliaro2026flexllm}
Gabriele Oliaro, Xupeng Miao, Xinhao Cheng, Vineeth Kada, Mengdi Wu, Ruohan
  Gao, Yingyi Huang, Remi Delacourt, April Yang, Yingcheng Wang, Colin Unger,
  and Zhihao Jia.
\newblock {FlexLLM}: Token-level co-serving of {LLM} inference and finetuning
  with {SLO} guarantees.
\newblock In \emph{Proceedings of the 23rd USENIX Symposium on Networked
  Systems Design and Implementation (NSDI)}, 2026.

\bibitem[{OpenAI}(2024)]{openai2024finetuning}
{OpenAI}.
\newblock {OpenAI} fine-tuning platform documentation.
\newblock \url{https://platform.openai.com/docs/guides/fine-tuning}, 2024.

\bibitem[Ouyang et~al.(2022)Ouyang, Wu, Jiang, Almeida, Wainwright, Mishkin,
  Zhang, Agarwal, Slama, Ray, Schulman, Hilton, Kelton, Miller, Simens, Askell,
  Welinder, Christiano, Leike, and Lowe]{ouyang2022instructgpt}
Long Ouyang, Jeffrey Wu, Xu~Jiang, Diogo Almeida, Carroll Wainwright, Pamela
  Mishkin, Chong Zhang, Sandhini Agarwal, Katarina Slama, Alex Ray, John
  Schulman, Jacob Hilton, Fraser Kelton, Luke Miller, Maddie Simens, Amanda
  Askell, Peter Welinder, Paul~F. Christiano, Jan Leike, and Ryan Lowe.
\newblock Training language models to follow instructions with human feedback.
\newblock In \emph{Advances in Neural Information Processing Systems
  (NeurIPS)}, volume~35, pages 27730--27744, 2022.

\bibitem[Qi et~al.(2024)Qi, Wan, Huang, and Lin]{qi2024zerobubble}
Penghui Qi, Xinyi Wan, Guangxing Huang, and Min Lin.
\newblock Zero bubble (almost) pipeline parallelism.
\newblock In \emph{International Conference on Learning Representations
  (ICLR)}, 2024.

\bibitem[{Qwen Team}(2025)]{qwen3_2025}
{Qwen Team}.
\newblock {Qwen3} technical report.
\newblock \emph{arXiv preprint arXiv:2505.09388}, 2025.

\bibitem[{Qwen Team}(2026{\natexlab{a}})]{qwen35_2026}
{Qwen Team}.
\newblock {Qwen3.5}.
\newblock \url{https://qwen.ai/blog?id=qwen3.5}, 2026{\natexlab{a}}.

\bibitem[{Qwen Team}(2026{\natexlab{b}})]{qwen38_2026}
{Qwen Team}.
\newblock {Qwen3.8}.
\newblock \url{https://qwen.ai/blog?id=qwen3.8}, 2026{\natexlab{b}}.

\bibitem[Rajbhandari et~al.(2020)Rajbhandari, Rasley, Ruwase, and
  He]{rajbhandari2020zero}
Samyam Rajbhandari, Jeff Rasley, Olatunji Ruwase, and Yuxiong He.
\newblock {ZeRO}: Memory optimizations toward training trillion parameter
  models.
\newblock In \emph{Proceedings of the International Conference for High
  Performance Computing, Networking, Storage and Analysis (SC)}, pages 1--16,
  2020.

\bibitem[Ren et~al.(2021)Ren, Rajbhandari, Aminabadi, Ruwase, Yang, Zhang, Li,
  and He]{ren2021zerooffload}
Jie Ren, Samyam Rajbhandari, Reza~Yazdani Aminabadi, Olatunji Ruwase, Shuangyan
  Yang, Minjia Zhang, Dong Li, and Yuxiong He.
\newblock {ZeRO-Offload}: Democratizing billion-scale model training.
\newblock In \emph{Proceedings of the USENIX Annual Technical Conference
  (USENIX ATC)}, pages 551--564, 2021.

\bibitem[Schulman(2025)]{schulman2025lorawithoutregret}
John Schulman.
\newblock {LoRA} without regret.
\newblock \emph{Connectionism}, 2025.
\newblock \doi{10.64434/tml.20250929}.

\bibitem[Sergeev and Del~Balso(2018)]{sergeev2018horovod}
Alexander Sergeev and Mike Del~Balso.
\newblock Horovod: Fast and easy distributed deep learning in {TensorFlow}.
\newblock \emph{arXiv preprint arXiv:1802.05799}, 2018.

\bibitem[Shen et~al.(2024)Shen, Wang, Delalleau, Zeng, Dong, Egert, Sun, Zhang,
  Jain, Taghibakhshi, Ausin, Aithal, and Kuchaiev]{shen2024nemoaligner}
Gerald Shen, Zhilin Wang, Olivier Delalleau, Jiaqi Zeng, Yi~Dong, Daniel Egert,
  Shengyang Sun, Jimmy Zhang, Sahil Jain, Ali Taghibakhshi, Markel~Sanz Ausin,
  Ashwath Aithal, and Oleksii Kuchaiev.
\newblock {NeMo-Aligner}: Scalable toolkit for efficient model alignment.
\newblock In \emph{Proceedings of the First Conference on Language Modeling
  (COLM)}, 2024.

\bibitem[Sheng et~al.(2025)Sheng, Zhang, Ye, Wu, Zhang, Zhang, Peng, Lin, and
  Wu]{sheng2025hybridflow}
Guangming Sheng, Chi Zhang, Zilingfeng Ye, Xibin Wu, Wang Zhang, Ru~Zhang,
  Yanghua Peng, Haibin Lin, and Chuan Wu.
\newblock {HybridFlow}: A flexible and efficient {RLHF} framework.
\newblock In \emph{Proceedings of the 20th European Conference on Computer
  Systems (EuroSys)}, pages 1279--1297, 2025.

\bibitem[Sheng et~al.(2026)Sheng, Tong, Wan, Zhang, Jia, Wu, Wu, Li, Zhang,
  Peng, Lin, Liu, and Wu]{sheng2025laminar}
Guangming Sheng, Yuxuan Tong, Borui Wan, Wang Zhang, Chaobo Jia, Xibin Wu, Yuqi
  Wu, Xiang Li, Chi Zhang, Yanghua Peng, Haibin Lin, Xin Liu, and Chuan Wu.
\newblock {Laminar}: A scalable asynchronous {RL} post-training framework.
\newblock In \emph{Proceedings of the 21st European Conference on Computer
  Systems (EuroSys)}, 2026.

\bibitem[Sheng et~al.(2024)Sheng, Cao, Li, Hooper, Lee, Yang, Chou, Zhu, Zheng,
  Keutzer, Gonzalez, and Stoica]{sheng2024slora}
Ying Sheng, Shiyi Cao, Dacheng Li, Coleman Hooper, Nicholas Lee, Shuo Yang,
  Christopher Chou, Banghua Zhu, Lianmin Zheng, Kurt Keutzer, Joseph~E.
  Gonzalez, and Ion Stoica.
\newblock {S-LoRA}: Serving thousands of concurrent {LoRA} adapters.
\newblock In \emph{Proceedings of Machine Learning and Systems (MLSys)},
  volume~6, pages 296--311, 2024.

\bibitem[Shoeybi et~al.(2019)Shoeybi, Patwary, Puri, LeGresley, Casper, and
  Catanzaro]{shoeybi2019megatron}
Mohammad Shoeybi, Mostofa Patwary, Raul Puri, Patrick LeGresley, Jared Casper,
  and Bryan Catanzaro.
\newblock {Megatron-LM}: Training multi-billion parameter language models using
  model parallelism.
\newblock \emph{arXiv preprint arXiv:1909.08053}, 2019.

\bibitem[{SiliconFlow}(2025)]{siliconflow2025lora}
{SiliconFlow}.
\newblock {SiliconFlow} ({SiliconCloud}): Online {LoRA} fine-tuning service.
\newblock \url{https://docs.siliconflow.com/cn/userguide/guides/fine-tune},
  2025.

\bibitem[Sun et~al.(2024)Sun, Huang, Zhao, Xiao, Zhang, Li, and
  Lin]{sun2024llumnix}
Biao Sun, Ziming Huang, Hanyu Zhao, Wencong Xiao, Xinyi Zhang, Yong Li, and Wei
  Lin.
\newblock Llumnix: Dynamic scheduling for large language model serving.
\newblock In \emph{Proceedings of the 18th USENIX Symposium on Operating
  Systems Design and Implementation (OSDI)}, pages 173--191, 2024.

\bibitem[{Tencent Cloud}(2026)]{tencent2026tionelora}
{Tencent Cloud}.
\newblock {Tencent Cloud TI-ONE}: Large model {LoRA} fine-tuning platform.
\newblock \url{https://cloud.tencent.com/document/product/851/74150}, 2026.

\bibitem[{Together AI}(2024)]{together2024finetuning}
{Together AI}.
\newblock Together {AI} fine-tuning platform.
\newblock \url{https://docs.together.ai/reference/finetune}, 2024.

\bibitem[Touvron et~al.(2023)Touvron, Lavril, Izacard, Martinet, Lachaux,
  Lacroix, Rozi{\`e}re, Goyal, Hambro, Azhar, Rodriguez, Joulin, Grave, and
  Lample]{touvron2023llama}
Hugo Touvron, Thibaut Lavril, Gautier Izacard, Xavier Martinet, Marie-Anne
  Lachaux, Timoth{\'e}e Lacroix, Baptiste Rozi{\`e}re, Naman Goyal, Eric
  Hambro, Faisal Azhar, Aurelien Rodriguez, Armand Joulin, Edouard Grave, and
  Guillaume Lample.
\newblock {LLaMA}: Open and efficient foundation language models.
\newblock \emph{arXiv preprint arXiv:2302.13971}, 2023.

\bibitem[{Volcano Engine Ark}(2026)]{volcengine2026arklora}
{Volcano Engine Ark}.
\newblock {Volcano Engine Ark}: {LoRA} model customization and reinforcement
  fine-tuning ({FinetuneLoRA}, {DPOLoRA}, and {GRPOLoRA}).
\newblock
  \url{https://ark.volcengine.com/region:cn-beijing/docs/fine-tuning-sdk},
  2026.

\bibitem[Wan et~al.(2026)Wan, Qi, Huang, Ruan, Lin, and Li]{wan2026odc}
Xinyi Wan, Penghui Qi, Guangxing Huang, Chaoyi Ruan, Min Lin, and Jialin Li.
\newblock Revisiting parameter server in {LLM} post-training.
\newblock In \emph{International Conference on Learning Representations
  (ICLR)}, 2026.

\bibitem[Wang et~al.(2025{\natexlab{a}})Wang, Yan, Cai, Yue, and
  Huang]{wang2025easydistill}
Chengyu Wang, Junbing Yan, Wenrui Cai, Yuanhao Yue, and Jun Huang.
\newblock {EasyDistill}: A comprehensive toolkit for effective knowledge
  distillation of large language models.
\newblock In \emph{Proceedings of the Conference on Empirical Methods in
  Natural Language Processing: System Demonstrations (EMNLP)}, pages 787--795,
  2025{\natexlab{a}}.

\bibitem[Wang et~al.(2026)Wang, Zhao, Ren, Zhou, Wang, Guan, Zhang, Li, Mo, Ma,
  Xiong, Guo, Liao, and Song]{wang2026tide}
Zejian Wang, Yifan Zhao, Kaihui Ren, Xiaoling Zhou, Yubin Wang, Chenhao Guan,
  Lin Zhang, Yufeng Li, Zhikang Mo, Zhuoru Ma, Yingtong Xiong, Jihu Guo, Yiqiao
  Liao, and Chengru Song.
\newblock The endgame of {FSDP} communication: Layout-aware collectives on copy
  engines, {RDMA}, and {NVSwitch}.
\newblock \emph{arXiv preprint arXiv:2610.38228}, 2026.

\bibitem[Wang et~al.(2025{\natexlab{b}})Wang, Cai, Xie, Pan, Guan, Chu, Wang,
  Li, Huang, Cai, Hao, and Ding]{wang2025wlbllm}
Zheng Wang, Anna Cai, Xinfeng Xie, Zaifeng Pan, Yue Guan, Weiwei Chu, Jie Wang,
  Shikai Li, Jianyu Huang, Chris Cai, Yuchen Hao, and Yufei Ding.
\newblock {WLB-LLM}: Workload-balanced {4D} parallelism for large language
  model training.
\newblock In \emph{Proceedings of the 19th USENIX Symposium on Operating
  Systems Design and Implementation (OSDI)}, pages 785--801,
  2025{\natexlab{b}}.

\bibitem[Wu et~al.(2024)Wu, Zhu, Zhang, Sun, Liu, and Jin]{wu2024dlora}
Bingyang Wu, Ruidong Zhu, Zili Zhang, Peng Sun, Xuanzhe Liu, and Xin Jin.
\newblock {dLoRA}: Dynamically orchestrating requests and adapters for {LoRA}
  {LLM} serving.
\newblock In \emph{Proceedings of the 18th USENIX Symposium on Operating
  Systems Design and Implementation (OSDI)}, pages 911--927, 2024.

\bibitem[Xiang et~al.(2026)Xiang, Zhang, Li, Liang, Zhang, Bao, Zhu, and
  Chen]{xiang2026sshsdp}
Chendong Xiang, Pengle Zhang, Jinliang Li, Zichen Liang, Jintao Zhang, Fan Bao,
  Jun Zhu, and Jianfei Chen.
\newblock {SS-HSDP}: Efficient and flexible sharded data parallelism via
  runtime--update decoupling.
\newblock \emph{arXiv preprint arXiv:2611.16467}, 2026.

\bibitem[Xiao et~al.(2020)Xiao, Ren, Li, Zhang, Hou, Li, Feng, Lin, and
  Jia]{xiao2020antman}
Wencong Xiao, Shiru Ren, Yong Li, Yang Zhang, Pengyang Hou, Zhi Li, Yihui Feng,
  Wei Lin, and Yangqing Jia.
\newblock {AntMan}: Dynamic scaling on {GPU} clusters for deep learning.
\newblock In \emph{Proceedings of the 14th USENIX Symposium on Operating
  Systems Design and Implementation (OSDI)}, pages 533--548, 2020.

\bibitem[Xue et~al.(2026)Xue, Pan, Cui, Chen, Zhang, He, and
  Guo]{xue2026muxtune}
Chunyu Xue, Yi~Pan, Weihao Cui, Quan Chen, Shulai Zhang, Bingsheng He, and
  Minyi Guo.
\newblock {MuxTune}: Efficient multi-task {LLM} fine-tuning in multi-tenant
  datacenters via spatial-temporal backbone multiplexing.
\newblock In \emph{Proceedings of the 23rd USENIX Symposium on Networked
  Systems Design and Implementation (NSDI)}, 2026.

\bibitem[Yan et~al.(2026)Yan, Wang, Jia, Venkataraman, and Wang]{yan2026plora}
Minghao Yan, Zhuang Wang, Zhen Jia, Shivaram Venkataraman, and Yida Wang.
\newblock {PLoRA}: Efficient concurrent {LoRA} training for large language
  models.
\newblock In \emph{Proceedings of the 43rd International Conference on Machine
  Learning (ICML)}, 2026.

\bibitem[Yao et~al.(2025)Yao, Tan, Liang, Zhang, Hu, Wu, Niu, Gong, Lin, and
  Xu]{yao2025hbpack}
Yongqiang Yao, Jingru Tan, Kaihuan Liang, Feizhao Zhang, Jiahao Hu, Shuo Wu,
  Yazhe Niu, Ruihao Gong, Dahua Lin, and Ningyi Xu.
\newblock Hierarchical balance packing: Towards efficient supervised
  fine-tuning for long-context {LLM}.
\newblock In \emph{Advances in Neural Information Processing Systems
  (NeurIPS)}, volume~38, 2025.

\bibitem[Ye et~al.(2025)Ye, Li, Hu, Lan, Sha, Zhang, Duan, Zuo, Lu, Zhou, and
  Tang]{ye2025mlora}
Zhengmao Ye, Dengchun Li, Zetao Hu, Tingfeng Lan, Jian Sha, Shicong Zhang, Lei
  Duan, Jie Zuo, Hui Lu, Yuanchun Zhou, and Mingjie Tang.
\newblock {mLoRA}: Fine-tuning {LoRA} adapters via highly-efficient pipeline
  parallelism in multiple {GPUs}.
\newblock \emph{Proceedings of the VLDB Endowment (PVLDB)}, 18\penalty0
  (6):\penalty0 1948--1961, 2025.

\bibitem[Yeung et~al.(2025)Yeung, Qi, Lin, and Wan]{yeung2025vocabpp}
Man~Tsung Yeung, Penghui Qi, Min Lin, and Xinyi Wan.
\newblock Balancing pipeline parallelism with vocabulary parallelism.
\newblock In \emph{Proceedings of Machine Learning and Systems (MLSys)},
  volume~7, 2025.

\bibitem[Yu et~al.(2022)Yu, Jeong, Kim, Kim, and Chun]{yu2022orca}
Gyeong-In Yu, Joo~Seong Jeong, Geon-Woo Kim, Soojeong Kim, and Byung-Gon Chun.
\newblock Orca: A distributed serving system for {Transformer}-based generative
  models.
\newblock In \emph{Proceedings of the 16th USENIX Symposium on Operating
  Systems Design and Implementation (OSDI)}, pages 521--538, 2022.

\bibitem[Yu et~al.(2026)Yu, Singh, Shi, Sadri, Zhang, and Fan]{yu2026marlaas}
Timothy Tin~Long Yu, Gursimran Singh, Ge~Shi, Hanieh Sadri, Yong Zhang, and
  Zhenan Fan.
\newblock {MARLaaS}: Multi-tenant asynchronous reinforcement learning as a
  service.
\newblock \emph{arXiv preprint arXiv:2605.08527}, 2026.

\bibitem[Zhang et~al.(2023)Zhang, Chen, Bukharin, Karampatziakis, He, Cheng,
  Chen, and Zhao]{zhang2023adalora}
Qingru Zhang, Minshuo Chen, Alexander Bukharin, Nikos Karampatziakis, Pengcheng
  He, Yu~Cheng, Weizhu Chen, and Tuo Zhao.
\newblock {AdaLoRA}: Adaptive budget allocation for parameter-efficient
  fine-tuning.
\newblock In \emph{International Conference on Learning Representations
  (ICLR)}, 2023.

\bibitem[Zhang et~al.(2025)Zhang, Du, Cao, and Xu]{zhang2025loquetier}
Yuchen Zhang, Hanyue Du, Chun Cao, and Jingwei Xu.
\newblock {Loquetier}: A virtualized multi-{LoRA} framework for unified {LLM}
  fine-tuning and serving.
\newblock In \emph{Advances in Neural Information Processing Systems
  (NeurIPS)}, volume~38, 2025.

\bibitem[Zhao et~al.(2024)Zhao, Wang, Abid, Angus, Garg, Kinnison, Sherstinsky,
  Molino, Addair, and Rishi]{zhao2024loraland}
Justin Zhao, Timothy Wang, Wael Abid, Geoffrey Angus, Arnav Garg, Jeffery
  Kinnison, Alex Sherstinsky, Piero Molino, Travis Addair, and Devvret Rishi.
\newblock {LoRA Land}: 310 fine-tuned {LLMs} that rival {GPT-4}, a technical
  report.
\newblock \emph{arXiv preprint arXiv:2405.00732}, 2024.

\bibitem[Zhao et~al.(2023)Zhao, Gu, Varma, Luo, Huang, Xu, Wright, Shojanazeri,
  Ott, Shleifer, Desmaison, Balioglu, Damania, Nguyen, Chauhan, Hao, Mathews,
  and Li]{zhao2023fsdp}
Yanli Zhao, Andrew Gu, Rohan Varma, Liang Luo, Chien-Chin Huang, Min Xu, Less
  Wright, Hamid Shojanazeri, Myle Ott, Sam Shleifer, Alban Desmaison, Can
  Balioglu, Pritam Damania, Bernard Nguyen, Geeta Chauhan, Yuchen Hao, Ajit
  Mathews, and Shen Li.
\newblock {PyTorch FSDP}: Experiences on scaling fully sharded data parallel.
\newblock \emph{Proceedings of the VLDB Endowment (PVLDB)}, 16\penalty0
  (12):\penalty0 3848--3860, 2023.

\bibitem[Zhao et~al.(2025)Zhao, Huang, Hu, Wang, Mao, Zhang, Zhang, Jiang, Wu,
  Ai, Wang, Zhou, and Chen]{zhao2025swift}
Yuze Zhao, Jintao Huang, Jinghan Hu, Xingjun Wang, Yunlin Mao, Daoze Zhang,
  Hong Zhang, Zeyinzi Jiang, Zhikai Wu, Baole Ai, Ang Wang, Wenmeng Zhou, and
  Yingda Chen.
\newblock {SWIFT}: A scalable lightweight infrastructure for fine-tuning.
\newblock In \emph{Proceedings of the AAAI Conference on Artificial
  Intelligence (AAAI)}, volume~39, pages 29733--29735, 2025.

\bibitem[Zheng et~al.(2022)Zheng, Li, Zhang, Zhuang, Chen, Huang, Wang, Xu,
  Zhuo, Xing, Gonzalez, and Stoica]{zheng2022alpa}
Lianmin Zheng, Zhuohan Li, Hao Zhang, Yonghao Zhuang, Zhifeng Chen, Yanping
  Huang, Yida Wang, Yuanzhong Xu, Danyang Zhuo, Eric~P. Xing, Joseph~E.
  Gonzalez, and Ion Stoica.
\newblock Alpa: Automating inter- and intra-operator parallelism for
  distributed deep learning.
\newblock In \emph{Proceedings of the 16th USENIX Symposium on Operating
  Systems Design and Implementation (OSDI)}, pages 559--578, 2022.

\bibitem[Zheng et~al.(2025)Zheng, Bao, Hou, Zheng, Fang, Huang, Li, Duanmu,
  Chen, Xu, Guo, Zheng, Jiang, Di, Wang, Ye, Lin, Chang, Lu, Liang, Zhai, and
  Liu]{zheng2025tritondist}
Size Zheng, Wenlei Bao, Qi~Hou, Xuegui Zheng, Jin Fang, Chenhui Huang, Tianqi
  Li, Haojie Duanmu, Renze Chen, Ruifan Xu, Yifan Guo, Ningxin Zheng, Ziheng
  Jiang, Xinyi Di, Dongyang Wang, Jianxi Ye, Haibin Lin, Li-Wen Chang, Liqiang
  Lu, Yun Liang, Jidong Zhai, and Xin Liu.
\newblock {Triton-Distributed}: Programming overlapping kernels on distributed
  {AI} systems with the {Triton} compiler.
\newblock \emph{arXiv preprint arXiv:2504.19442}, 2025.

\bibitem[Zheng et~al.(2024{\natexlab{a}})Zheng, Zhang, Zhang, Ye, and
  Luo]{zheng2024llamafactory}
Yaowei Zheng, Richong Zhang, Junhao Zhang, Yanhan Ye, and Zheyan Luo.
\newblock {LlamaFactory}: Unified efficient fine-tuning of 100+ language
  models.
\newblock In \emph{Proceedings of the 62nd Annual Meeting of the Association
  for Computational Linguistics: System Demonstrations (ACL)}, pages 400--410,
  2024{\natexlab{a}}.

\bibitem[Zheng et~al.(2024{\natexlab{b}})Zheng, Jiao, Yang, Chen, Liu, Wang,
  Xu, Wang, and Li]{zheng2024icpp_multilora}
Ying Zheng, Lei Jiao, Han Yang, Lulu Chen, Ying Liu, Yuxiao Wang, Yuedong Xu,
  Xin Wang, and Zongpeng Li.
\newblock Online scheduling and pricing for multi-{LoRA} fine-tuning tasks.
\newblock In \emph{Proceedings of the 53rd International Conference on Parallel
  Processing (ICPP)}, pages 357--366, 2024{\natexlab{b}}.

\bibitem[Zhou et~al.(2022)Zhou, Wei, Zhang, and Sun]{zhou2022pets}
Zhe Zhou, Xuechao Wei, Jiejing Zhang, and Guangyu Sun.
\newblock {PetS}: A unified framework for parameter-efficient {Transformers}
  serving.
\newblock In \emph{Proceedings of the USENIX Annual Technical Conference
  (USENIX ATC)}, pages 489--504, 2022.

\bibitem[Zhu et~al.(2026)Zhu, Su, Ding, Song, Wang, and
  Pekhimenko]{zhu2026lorafusion}
Zhanda Zhu, Qidong Su, Yaoyao Ding, Kevin Song, Shang Wang, and Gennady
  Pekhimenko.
\newblock {LoRAFusion}: Efficient {LoRA} fine-tuning for {LLMs}.
\newblock In \emph{Proceedings of the 21st European Conference on Computer
  Systems (EuroSys)}, 2026.

\bibitem[Zuo et~al.(2026)Zuo, Feng, Liu, Wang, Ye, Cao, Wang, and
  Wang]{zuo2026alto}
Jingwei Zuo, Xinze Feng, Zien Liu, Kaijian Wang, Fanjiang Ye, Ye~Cao, Zhuang
  Wang, and Yuke Wang.
\newblock {ALTO}: Adaptive {LoRA} tuning and orchestration for heterogeneous
  {LoRA} training workloads.
\newblock \emph{arXiv preprint arXiv:2604.05426}, 2026.

\end{thebibliography}

\clearpage
\beginappendix
\renewcommand{\thefigure}{\thesection.\arabic{figure}}
\renewcommand{\thetable}{\thesection.\arabic{table}}
\makeatletter
\@addtoreset{figure}{section}
\@addtoreset{table}{section}
\makeatother
\section{Convergence and Numerical Equivalence}
\label{app:convergence}

\begin{figure}[!ht]
  \centering
  \includegraphics[width=\textwidth]{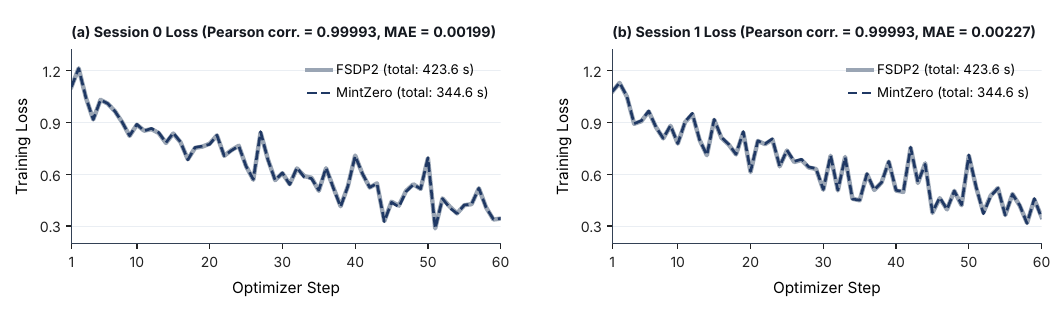}
  \caption{{\sffamily\bfseries Training loss equivalence across $60$ optimizer steps on \qwensmall ($4$ GPUs, LoRA rank $r{=}32$, $S{=}2$ concurrent sessions, $K{=}4$ mixed sequences per step, up to $4{,}096$ tokens per sequence).} Synchronous FSDP2 (solid) and \sys (dashed) follow matching trajectories across both {\sffamily\bfseries (a)} Session~0 (Pearson correlation of $0.99993$) and {\sffamily\bfseries (b)} Session~1 (Pearson correlation of $0.99993$), while \sys finishes the $60$ steps $1.23\times$ faster ($344.6\text{ s}$ vs.\ $423.6\text{ s}$).}
  \label{fig:app_convergence}
\end{figure}

As proven in \S\ref{sec:dp_correctness}, \sys preserves exact synchronous step semantics within every session. All microbatches ahead of an optimizer boundary evaluate gradients against identical base weights and the same session adapter version $\nu_s$. The host then normalizes accumulated gradients once per step by the step's total supervised token count. On \qwen (rank $r=32$), initial step evaluation confirms bitwise identical loss between synchronous FSDP2 and \sys.

To verify training convergence under concurrent execution, we run $60$ consecutive optimizer steps across $S=2$ concurrent LoRA sessions on \qwensmall (Figure~\ref{fig:app_convergence}). Each session runs across $4$ GPUs at LoRA rank $r=32$ with learning rate $10^{-4}$, gradient norm clip $1.0$, and $K=4$ mixed sequences of up to $4{,}096$ tokens per step. Synchronous FSDP2 and \sys share identical initial random seeds and batch orderings. On Session~0, Step~1 loss matches exactly ($1.10582$ vs.\ $1.10582$, $\Delta = 0.00000$), and Step~60 loss converges to $0.34352$ vs.\ $0.34413$ (mean over the last five steps: $0.40706$ vs.\ $0.40731$, $+0.06\%$). Across all $60$ steps, Session~0 shows a mean absolute error (MAE) of $0.00199$ ($0.35\%$, median $0.00175$) with a Pearson correlation of $0.99993$. On Session~1, Step~1 loss likewise matches ($1.07877$ vs.\ $1.07877$, $\Delta = 0.00000$), and Step~60 loss reaches $0.35257$ vs.\ $0.34596$ (last five steps: $0.40567$ vs.\ $0.40513$, $-0.13\%$). Across all $60$ steps, Session~1 shows an MAE of $0.00227$ ($0.40\%$, median $0.00193$) with a Pearson correlation of $0.99993$. Over the exact same $60$ steps, \sys reduces total completion time from $423.6\text{ s}$ to $344.6\text{ s}$ ($1.23\times$ faster).
\FloatBarrier

\section{Detailed Experimental Breakdowns}
\begingroup\setcounter{topnumber}{5}\setcounter{totalnumber}{5}\renewcommand{\topfraction}{0.97}\renewcommand{\textfraction}{0.03}\renewcommand{\floatpagefraction}{0.80}\setlength{\floatsep}{8pt plus 2pt minus 2pt}\setlength{\textfloatsep}{10pt plus 2pt minus 2pt}\setlength{\abovecaptionskip}{4pt}\setlength{\belowcaptionskip}{4pt}\makeatletter\setlength{\@fpsep}{8pt plus 2pt minus 2pt}\setlength{\@fptop}{0pt}\setlength{\@fpbot}{0pt plus 1fil}\makeatother
\label{app:tables}

Tables~\ref{tab:app_dataplane}--\ref{tab:app_alto_burst} report the complete numeric breakdowns backing \S\ref{sec:dp_ledger} and \S\ref{sec:eval_comm}--\S\ref{sec:eval_case}. Table~\ref{tab:app_dataplane} details LoRA gradient offload, adapter fetch, and optimizer latency breakdowns across LoRA ranks $r \in \{16, 32, 64\}$ (\S\ref{sec:eval_comm}). On supplemental uniform runs with a single session ($S{=}1, K{=}W$) at $W{=}8$ and $32\text{K}$ tokens, \sys reaches $13{,}156.4$ vs.\ $12{,}397.4\text{ tok/s}$ ($1.06\times$) on \qwensmall and $4{,}407.9$ vs.\ $4{,}282.3\text{ tok/s}$ ($1.03\times$) on \qwen; at $W{=}4$ and $128\text{K}$ tokens on \qwen, exposed communication time in the forward pass drops from $658.6$ to $144.4\text{ ms}$ ($78.1\%$ reduction). Table~\ref{tab:app_optim} reports host CPU optimizer contention across $P \in \{1, 2, 4, 8\}$ simultaneous session completions (\S\ref{sec:dp_ledger}). Table~\ref{tab:app_odc} presents barrier waiting profiles for official ODC CUDA IPC on \qwensmall and \qwentiny alongside controlled comparisons against the idealized offline upper bound \textbf{ODC (LoRA UB)} (\S\ref{sec:eval_odc}). Table~\ref{tab:app_lorafusion} documents the seven evaluation alignment conditions for the LoRAFusion comparison (\S\ref{sec:eval_lorafusion}). Table~\ref{tab:app_e1_full} lists all five continuous concurrency and sequence length scaling sweeps, session completion time (JCT) ratios (FSDP2 mean JCT divided by \sys mean JCT), and standalone validations against stock PyTorch FSDP2 with PEFT (\S\ref{sec:eval_odc}). Under simultaneous $t{=}0$ arrivals at $S{=}16, K{=}W$, synchronous FSDP2 under FIFO scheduling finishes early queued sessions one by one, whereas \sys reduces overall workload makespan by a factor of $1.62\times$--$1.90\times$ across both models. Finally, Table~\ref{tab:app_alto_burst} details the bursty arrival comparison against \textbf{Static Binding}, modeled on rank-local adapter ownership in ALTO~\citep{zuo2026alto} (\S\ref{sec:eval_case}).

\begin{table}[!ht]
  \centering
  \caption{LoRA gradient offload, adapter fetch, and optimizer latency breakdown across LoRA ranks ($r \in \{16, 32, 64\}$, $S{=}1, K{=}W$; \S\ref{sec:eval_comm}). {\sffamily\bfseries FSDP2 Opt} measures pure gradient reduction and AdamW kernel time excluding allocator cache maintenance.}
  \label{tab:app_dataplane}
  \scriptsize
  \setlength{\tabcolsep}{0pt}
  \renewcommand{\arraystretch}{1.01}
  \begin{tabular*}{\textwidth}{@{\extracolsep{\fill}} l c c c c c c @{}}
    \toprule
    {\bfseries Configuration} & {\bfseries Rank $\bm{r}$} & {\bfseries Grad.\ (MB)} & {\bfseries Offload (ms / \% FB)} & {\bfseries Fetch (ms)} & {\bfseries FSDP2 Opt (ms)} & {\bfseries Host Opt (ms)} \\
    \midrule
    9B ($W{=}4$, 16K)         & 16 / 32 / 64 & 180 / 361 / 722   & 89.5 (1.04\%) / 118.6 (1.37\%) / 161.0 (1.84\%)  & 38 / 66 / 125   & 324 / 416 / 927     & 385 / 465 / 521 \\
    9B ($W{=}4$, 64K)         & 32 / 64      & 361 / 722         & 102.3 (0.25\%) / 158.1 (0.39\%)                  & 61 / 124        & 394 / 739           & 434 / 576 \\
    27B ($W{=}4$, 16K)        & 16 / 32 / 64 & 460 / 921 / 1,842 & 209.6 (0.79\%) / 251.4 (0.93\%) / 517.4 (1.90\%) & 134 / 216 / 409 & 588 / 1,078 / 1,660 & 673 / 1,171 / 1,164 \\
    27B ($W{=}4 / 8$, 64K)    & 32           & 921               & 196.0 (0.16\%) / 190.1 (0.15\%)                  & 240 / 408       & 1,026 / 1,209       & 1,130 / 932 \\
    27B ($W{=}4$, 128K)       & 32           & 921               & 282.1 (0.09\%)                                   & 210             & 1,139               & 1,302 \\
    \bottomrule
  \end{tabular*}
\end{table}

\begin{table}[!ht]
  \centering
  \caption{Host CPU optimizer contention across $P$ simultaneous session completions on \qwen (LoRA rank $r{=}32$; \S\ref{sec:dp_ledger}; {\sffamily\bfseries First Unblock} measures elapsed time until the earliest of the $P$ sessions finishes its update and unblocks its queue; {\sffamily\bfseries Total}, {\sffamily\bfseries First Unblock}, and {\sffamily\bfseries Median} report medians across repeated trials, whereas {\sffamily\bfseries Max} reports the highest latency of any single session across trials).}
  \label{tab:app_optim}
  \scriptsize
  \setlength{\tabcolsep}{0pt}
  \renewcommand{\arraystretch}{1.01}
  \begin{tabular*}{\textwidth}{@{\extracolsep{\fill}} c r r r r r r r r c @{}}
    \toprule
    & \multicolumn{4}{c}{{\bfseries Concurrent Host Workers ($\bm{P}$ Threads)}} & \multicolumn{4}{c}{{\bfseries Serial Host Worker (Single Thread)}} & \\
    \cmidrule(lr){2-5} \cmidrule(lr){6-9}
    {\bfseries $\bm{P}$} & {\bfseries Total (s)} & {\bfseries First Unblock (s)} & {\bfseries Median (s)} & {\bfseries Max (s)} & {\bfseries Total (s)} & {\bfseries First Unblock (s)} & {\bfseries Median (s)} & {\bfseries Max (s)} & {\bfseries Speedup over Serial} \\
    \midrule
    1 & 1.038 & 1.021 & 1.021 & 1.079 & 1.057 & 1.045 & 1.045 & 1.083 & {\bfseries 1.02$\bm{\times}$ faster} \\
    2 & {\bfseries 1.401} & 1.270 & 1.329 & 2.069 & 2.024 & 1.021 & 1.480 & 2.090 & {\bfseries 1.44$\bm{\times}$ faster} \\
    4 & 3.690 & 1.106 & 2.411 & 3.796 & 3.740 & 0.993 & 2.334 & 3.889 & 1.01$\times$ faster \\
    8 & 8.662 & 1.172 & 5.153 & 8.700 & {\bfseries 7.573} & {\bfseries 0.976} & {\bfseries 4.338} & {\bfseries 7.789} & 0.87$\times$ ($+14.4\%$ time) \\
    \bottomrule
  \end{tabular*}
\end{table}

\begin{table}[!ht]
  \centering
  \caption{Synchronization barrier analysis across official ODC CUDA IPC with PEFT LoRA ($4$ GPUs, rank $r{=}32$) and controlled baselines on the shared execution stack ($L_{\max}{=}64\text{K}$; \S\ref{sec:eval_odc}).}
  \label{tab:app_odc}
  \scriptsize
  \setlength{\tabcolsep}{0pt}
  \renewcommand{\arraystretch}{1.01}
  \begin{tabular*}{\textwidth}{@{\extracolsep{\fill}} l r r r r r c @{}}
    \toprule
    \multicolumn{7}{c}{{\bfseries (a) Official ODC CUDA IPC + PEFT LoRA on \qwensmall and \qwentiny ($4$ GPUs, rank $r{=}32$)}} \\
    \midrule
    {\bfseries Model \& Workload} & {\bfseries FSDP2 (tok/s)} & {\bfseries ODC IPC (tok/s)} & {\bfseries Speedup} & {\bfseries Mean Wait (ms)} & {\bfseries Max Wait (ms)} & {\bfseries Cluster Barrier Idle} \\
    \midrule
    9B: Uniform $1$ microbatch/GPU ($[16\text{K}]{\times}4$)             &  7,973.5 &  7,990.6 & 1.0021$\times$ &     27.5 &     42.1 &  0.3\% \\
    9B: Skewed $1$ microbatch/GPU ($[16\text{K}, 4\text{K}, 4\text{K}, 4\text{K}]$) &  3,492.4 &  3,494.2 & 1.0005$\times$ &  4,669.8 &  6,227.8 & {\bfseries 56.9\%} \\
    9B: Skewed $1$ microbatch/GPU ($[32\text{K}, 4\text{K}, 4\text{K}, 4\text{K}]$) &  2,492.9 &  2,494.1 & 1.0005$\times$ & 12,062.0 & 16,085.0 & {\bfseries 66.8\%} \\
    9B: Skewed $4$ microbatches/GPU ($L_{\max}{=}16\text{K}$, LB)          &  6,695.0 &  7,913.8 & 1.1821$\times$ &    421.5 &    764.0 &  3.3\% \\
    9B: Skewed $4$ microbatches/GPU ($L_{\max}{=}32\text{K}$, LB)          &  5,385.5 &  7,535.6 & 1.3992$\times$ &    835.7 &  1,641.2 &  4.7\% \\
    \midrule
    1.7B: Uniform $1$ microbatch/GPU ($[16\text{K}]{\times}4$)           & 25,701.1 & 25,732.6 & 1.0012$\times$ &      9.8 &     25.1 &  0.4\% \\
    1.7B: Skewed $1$ microbatch/GPU ($[16\text{K}, 4\text{K}, 4\text{K}, 4\text{K}]$) & 11,257.2 & 11,314.6 & 1.0051$\times$ &  1,564.8 &  2,088.3 & {\bfseries 61.8\%} \\
    1.7B: Skewed $1$ microbatch/GPU ($[32\text{K}, 4\text{K}, 4\text{K}, 4\text{K}]$) &  6,014.6 &  6,021.2 & 1.0011$\times$ &  5,275.9 &  7,036.6 & {\bfseries 70.5\%} \\
    1.7B: Skewed $4$ microbatches/GPU ($L_{\max}{=}16\text{K}$, LB)        & 24,342.2 & 28,328.0 & 1.1637$\times$ &    322.2 &    704.3 &  8.9\% \\
    1.7B: Skewed $4$ microbatches/GPU ($L_{\max}{=}32\text{K}$, LB)        & 14,783.1 & 18,090.4 & 1.2237$\times$ &  1,998.3 &  2,932.9 & {\bfseries 26.7\%} \\
    \bottomrule
  \end{tabular*}

  \vspace{4pt}
  \begin{tabular*}{\textwidth}{@{\extracolsep{\fill}} l r r r r c c @{}}
    \toprule
    \multicolumn{7}{c}{{\bfseries (b) Shared Stack Against Idealized Offline Upper Bound ODC (LoRA UB) ($L_{\max}{=}64\text{K}$; $2$ Requests Merged Offline per Step in W3--W4)}} \\
    \midrule
    {\bfseries Workload ($\bm{W}, \bm{S}, \bm{K}$)} & {\bfseries Tokens} & {\bfseries FSDP2 (tok/s)} & {\bfseries ODC UB (tok/s)} & {\bfseries \sys (tok/s)} & {\bfseries Speedup over FSDP2} & {\bfseries Gain over ODC UB} \\
    \midrule
    W1: \qwensmall ($W{=}4, S{=}1, K{=}16$)  &   689,152 &  6,223.3 &  6,545.1 &  6,531.8 & 1.050$\times$ & $-0.2\%$ \\
    W1: \qwen ($W{=}4, S{=}1, K{=}16$)       &   325,120 &  2,091.7 &  2,143.7 &  2,158.1 & 1.032$\times$ & $+0.7\%$ \\
    W1: \qwensmall ($W{=}8, S{=}1, K{=}32$)  & 1,447,936 & 12,009.2 & 12,769.3 & 12,765.7 & 1.063$\times$ & $0.0\%$ \\
    W2: \qwensmall ($W{=}4, S{=}1, K{=}4$)   &   328,192 &  2,573.6 &  2,560.2 &  2,562.3 & 0.996$\times$ & $+0.1\%$ \\
    W3: \qwensmall ($W{=}4, S{=}8, K{=}4$)   &   692,714 &  3,486.9 &  5,517.9 & {\bfseries  6,316.0} & {\bfseries 1.811$\bm{\times}$} & {\bfseries +14.5\%} \\
    W3: \qwen ($W{=}4, S{=}8, K{=}4$)        &   692,714 &  1,174.3 &  1,874.4 & {\bfseries  2,191.4} & {\bfseries 1.866$\bm{\times}$} & {\bfseries +16.9\%} \\
    W3: \qwensmall ($W{=}8, S{=}8, K{=}8$)   & 1,336,010 &  6,192.1 & 10,360.4 & {\bfseries 12,547.1} & {\bfseries 2.026$\bm{\times}$} & {\bfseries +21.1\%} \\
    W4: \qwensmall ($W{=}4, S{=}8, K{=}2$)   &   357,866 &  2,144.5 &  3,703.7 & {\bfseries  4,115.1} & {\bfseries 1.919$\bm{\times}$} & {\bfseries +11.1\%} \\
    W5: \qwensmall ($W{=}4, S{=}4, K{=}16$)  & 2,010,112 &  6,833.9 &  6,924.9 & {\bfseries  6,991.4} & 1.023$\times$ & $+1.0\%$ \\
    W5: \qwen ($W{=}4, S{=}4, K{=}16$)       &   931,758 &  2,243.1 &  2,275.9 & {\bfseries  2,344.9} & 1.045$\times$ & $+3.0\%$ \\
    W5: \qwensmall ($W{=}8, S{=}4, K{=}32$)  & 1,968,128 & 12,967.9 & 13,274.1 & {\bfseries 13,988.3} & 1.079$\times$ & {\bfseries +5.4\%} \\
    \bottomrule
  \end{tabular*}
\end{table}

\begin{table}[!ht]
  \centering
  \caption{Seven evaluation alignment conditions against LoRAFusion on \qwen (rank $r{=}32$, $\alpha{=}32$, Mixed summarization benchmark, $1{,}600$ samples, global batch size $16$; \S\ref{sec:eval_lorafusion}).}
  \label{tab:app_lorafusion}
  \scriptsize
  \setlength{\tabcolsep}{0pt}
  \renewcommand{\arraystretch}{1.01}
  \begin{tabular*}{\textwidth}{@{\extracolsep{\fill}} l l l @{}}
    \toprule
    {\bfseries Dimension} & {\bfseries LoRAFusion (Pipeline Parallelism)} & {\bfseries \sys (Asynchronous Sharded Data Parallelism)} \\
    \midrule
    Sequence length regime       & Short sequences ($\text{cap}=4{,}096$), minimal attention skew & Identical $\text{cap}=4{,}096$ corpus \\
    Scheduling horizon           & Offline global MILP schedule (solver time excluded)           & Online arrival dispatch (scheduling time included) \\
    Multi-LoRA operator stack    & Fused Triton multi-LoRA kernels ($23{,}300$ calls at $8$ GPUs, $8$ adapters) & Standard indexed multi-LoRA kernels \\
    Target linear projections    & Identical backbone linear projection modules ($r{=}32$)       & Identical backbone linear projection modules ($r{=}32$) \\
    Activation memory management & Activation checkpointing enabled                              & Activation checkpointing enabled \\
    Optimizer step frequency     & $96$ global steps ($8$ GPUs, $8$ adapters)                    & $104$ online steps ($8.3\%$ more updates) \\
    Throughput accounting        & Scheduled packed tokens ($1{,}776{,}928$ at $8$ GPUs, $8$ adapters) / run time & Exact dataset tokens ($1{,}714{,}516$) / makespan \\
    \bottomrule
  \end{tabular*}
\end{table}

\begin{table}[!ht]
  \centering
  \caption{Continuous concurrency and sequence length scaling curves (tok/s), mean session completion time ratios ({\sffamily\bfseries JCT Ratio}), and standalone stock PyTorch FSDP2 + PEFT validation (\S\ref{sec:eval_odc}, rank $r{=}32$). At $W{=}8, K{=}2$, Optimized FSDP2 incurs adapter pool dispatch across the $W{-}K$ padded ranks.}
  \label{tab:app_e1_full}
  \scriptsize
  \setlength{\tabcolsep}{0pt}
  \renewcommand{\arraystretch}{1.01}
  \begin{tabular*}{\textwidth}{@{\extracolsep{\fill}} l c r r c c r r c c @{}}
    \toprule
    \multicolumn{10}{c}{{\bfseries (a) Five Continuous Concurrency and Sequence Length Scaling Sweeps}} \\
    \midrule
    & & \multicolumn{4}{c}{{\bfseries \qwensmall}} & \multicolumn{4}{c}{{\bfseries \qwen}} \\
    \cmidrule(lr){3-6} \cmidrule(lr){7-10}
    {\bfseries Sweep / Regime} & {\bfseries Point} & {\bfseries FSDP2} & {\bfseries \sys} & {\bfseries Speedup} & {\bfseries JCT Ratio} & {\bfseries FSDP2} & {\bfseries \sys} & {\bfseries Speedup} & {\bfseries JCT Ratio} \\
    \midrule
    $W{=}4, K{=}2, L_{\max}{=}64\text{K}$ & $S{=}1$ & 1,802.5 & 1,809.3 & 1.00$\times$ & 1.00$\times$ & 615.9 & 615.8 & 1.00$\times$ & 1.00$\times$ \\
     & $S{=}2$ & 2,156.8 & 2,224.1 & 1.03$\times$ & 1.54$\times$ & 740.6 & 765.2 & 1.03$\times$ & 1.39$\times$ \\
     & $S{=}4$ & 2,251.8 & 3,432.2 & 1.52$\times$ & 2.46$\times$ & 794.5 & 1,117.9 & 1.41$\times$ & 1.96$\times$ \\
     & $S{=}8$ & 2,421.3 & 5,710.5 & 2.36$\times$ & 2.54$\times$ & 801.8 & 1,885.3 & 2.35$\times$ & 2.08$\times$ \\
     & $S{=}16$ & 2,287.2 & 6,278.9 & 2.75$\times$ & 2.21$\times$ & 725.5 & 1,990.1 & 2.74$\times$ & 2.04$\times$ \\
     & $S{=}32$ & 2,322.5 & 6,743.6 & 2.90$\times$ & 2.40$\times$ & 762.3 & 2,073.2 & 2.72$\times$ & 1.98$\times$ \\
    \midrule
    $W{=}8, K{=}2, L_{\max}{=}64\text{K}$ & $S{=}1$ & 1,747.2 & 1,812.4 & 1.04$\times$ & 1.04$\times$ & 602.3 & 616.4 & 1.02$\times$ & 1.02$\times$ \\
     & $S{=}2$ & 2,097.9 & 2,226.1 & 1.06$\times$ & 1.59$\times$ & 721.1 & 763.2 & 1.06$\times$ & 1.41$\times$ \\
     & $S{=}4$ & 2,198.3 & 3,238.3 & 1.47$\times$ & 2.87$\times$ & 768.1 & 1,099.3 & 1.43$\times$ & 2.38$\times$ \\
     & $S{=}8$ & 2,331.0 & 6,353.1 & 2.73$\times$ & 4.50$\times$ & 767.4 & 1,974.0 & 2.57$\times$ & 3.70$\times$ \\
     & $S{=}16$ & 2,207.8 & 10,909.4 & 4.94$\times$ & {\bfseries 4.89$\bm{\times}$} & 735.4 & 3,708.6 & {\bfseries 5.04$\bm{\times}$} & {\bfseries 4.71$\bm{\times}$} \\
     & $S{=}32$ & 2,187.1 & 12,194.2 & {\bfseries 5.58$\bm{\times}$} & 4.55$\times$ & 702.8 & 3,462.3 & 4.93$\times$ & 3.68$\times$ \\
    \midrule
    $W{=}4, K{=}4, L_{\max}{=}64\text{K}$ & $S{=}1$ & 2,671.6 & 2,717.6 & 1.02$\times$ & 1.02$\times$ & 902.1 & 903.0 & 1.00$\times$ & 1.00$\times$ \\
     & $S{=}2$ & 3,925.2 & 4,223.1 & 1.08$\times$ & 1.33$\times$ & 1,268.9 & 1,322.1 & 1.04$\times$ & 1.21$\times$ \\
     & $S{=}4$ & 4,207.1 & 5,825.8 & 1.38$\times$ & 1.38$\times$ & 1,342.9 & 1,996.7 & 1.49$\times$ & 1.46$\times$ \\
     & $S{=}8$ & 4,212.7 & 6,480.7 & 1.54$\times$ & 1.40$\times$ & 1,435.2 & 2,169.0 & 1.51$\times$ & 1.19$\times$ \\
     & $S{=}16$ & 4,182.7 & 6,810.1 & 1.63$\times$ & 1.26$\times$ & 1,326.8 & 2,155.8 & 1.62$\times$ & 0.94$\times$ \\
    \midrule
    $W{=}8, K{=}8, L_{\max}{=}64\text{K}$ & $S{=}1$ & 4,166.4 & 4,238.5 & 1.02$\times$ & 1.02$\times$ & 1,271.2 & 1,295.6 & 1.02$\times$ & 1.02$\times$ \\
     & $S{=}2$ & 6,332.6 & 6,415.6 & 1.01$\times$ & 1.07$\times$ & 2,113.0 & 2,286.2 & 1.08$\times$ & 1.20$\times$ \\
     & $S{=}4$ & 6,883.1 & 9,681.4 & 1.41$\times$ & 1.26$\times$ & 2,306.9 & 3,541.6 & 1.54$\times$ & 1.43$\times$ \\
     & $S{=}8$ & 7,212.1 & 12,193.2 & 1.69$\times$ & 1.31$\times$ & 2,439.4 & 4,342.5 & 1.78$\times$ & 1.38$\times$ \\
     & $S{=}16$ & 6,974.6 & 13,235.4 & {\bfseries 1.90$\bm{\times}$} & 1.47$\times$ & 2,348.5 & 4,349.7 & {\bfseries 1.85$\bm{\times}$} & 0.95$\times$ \\
    \midrule
    $W{=}4, S{=}8, K{=}2$ Length Sweep & $16\text{K}$ & 2,218.4 & 5,407.2 & 2.44$\times$ & 2.53$\times$ & 763.8 & 1,916.4 & 2.51$\times$ & 2.38$\times$ \\
     & $32\text{K}$ & 2,435.5 & 5,595.9 & 2.30$\times$ & 2.34$\times$ & 809.3 & 1,797.5 & 2.22$\times$ & 2.38$\times$ \\
     & $64\text{K}$ & 2,421.3 & 5,710.5 & 2.36$\times$ & 2.54$\times$ & 801.8 & 1,885.3 & 2.35$\times$ & 2.08$\times$ \\
     & $128\text{K}$ & 2,140.9 & 4,549.9 & 2.13$\times$ & 2.19$\times$ & 711.5 & 1,660.3 & 2.33$\times$ & 1.25$\times$ \\
    \bottomrule
  \end{tabular*}

  \vspace{4pt}
  \begin{tabular*}{\textwidth}{@{\extracolsep{\fill}} l c r r r c c @{}}
    \toprule
    \multicolumn{7}{c}{{\bfseries (b) Standalone Validation Against Stock PyTorch FSDP2 + PEFT ($L_{\max}{=}64\text{K}$, tok/s)}} \\
    \midrule
    & & \multicolumn{3}{c}{{\bfseries Throughput (tok/s)}} & \multicolumn{2}{c}{{\bfseries Speedup over Baseline}} \\
    \cmidrule(lr){3-5} \cmidrule(lr){6-7}
    {\bfseries Configuration} & {\bfseries Model} & {\bfseries Stock PyTorch} & {\bfseries Optimized FSDP2} & {\bfseries \sys} & {\bfseries Stock PyTorch} & {\bfseries Optimized FSDP2} \\
    \midrule
    $W{=}4, S{=}1, K{=}4$   & \qwensmall & 2,132.4 & 2,671.6 & {\bfseries  2,717.6} & {\bfseries 1.27$\bm{\times}$} & 1.02$\times$ \\
    $W{=}4, S{=}8, K{=}4$   & \qwensmall & 2,580.7 & 4,212.7 & {\bfseries  6,480.7} & {\bfseries 2.51$\bm{\times}$} & 1.54$\times$ \\
    $W{=}8, S{=}8, K{=}8$   & \qwensmall & 6,050.8 & 7,212.1 & {\bfseries 12,193.2} & {\bfseries 2.02$\bm{\times}$} & 1.69$\times$ \\
    $W{=}4, S{=}8, K{=}2$   & \qwensmall & 2,319.7 & 2,421.3 & {\bfseries  5,710.5} & {\bfseries 2.46$\bm{\times}$} & 2.36$\times$ \\
    $W{=}8, S{=}16, K{=}2$  & \qwensmall & 2,459.8 & 2,207.8 & {\bfseries 10,909.4} & {\bfseries 4.44$\bm{\times}$} & 4.94$\times$ \\
    $W{=}4, S{=}8, K{=}4$   & \qwen      & 1,155.3 & 1,435.2 & {\bfseries  2,169.0} & {\bfseries 1.88$\bm{\times}$} & 1.51$\times$ \\
    $W{=}8, S{=}8, K{=}8$   & \qwen      & 2,267.2 & 2,439.4 & {\bfseries  4,342.5} & {\bfseries 1.92$\bm{\times}$} & 1.78$\times$ \\
    $W{=}8, S{=}16, K{=}2$  & \qwen      &   803.4 &   735.4 & {\bfseries  3,708.6} & {\bfseries 4.62$\bm{\times}$} & 5.04$\times$ \\
    \bottomrule
  \end{tabular*}
\end{table}

\begin{table}[!ht]
  \centering
  \caption{Controlled bursty online arrival evaluation across $4$ GPUs ($S{=}8$ concurrent sessions mixing $6$ steady streams with $2$ heavy bursts, LoRA rank $r{=}32$; \S\ref{sec:eval_case}).}
  \label{tab:app_alto_burst}
  \scriptsize
  \setlength{\tabcolsep}{0pt}
  \renewcommand{\arraystretch}{1.01}
  \begin{tabular*}{\textwidth}{@{\extracolsep{\fill}} l l r c c r r r @{}}
    \toprule
    {\bfseries Model (Total Tokens)} & {\bfseries Policy Variant} & {\bfseries Throughput (tok/s)} & {\bfseries Speedup} & {\bfseries Mean GPU Util.} & {\bfseries Makespan (s)} & {\bfseries Mean JCT (s)} & {\bfseries Max JCT (s)} \\
    \midrule
    \qwensmall ($2.28\text{M}$) & Static Binding      & 4,211.0 & 1.00$\times$ & 56.6\% & 541.8 & 301.3 & 526.7 \\
                                & \sys (No Steal)    & 6,907.6 & 1.64$\times$ & 92.8\% & 330.3 & 294.4 & 310.3 \\
                                & {\bfseries \sys}   & {\bfseries 7,021.9} & {\bfseries 1.67$\bm{\times}$} & {\bfseries 94.5\%} & {\bfseries 324.9} & {\bfseries 274.1} & {\bfseries 304.9} ($1.73\times$ faster) \\
    \midrule
    \qwen ($1.49\text{M}$)      & Static Binding      & 1,328.4 & 1.00$\times$ & 55.6\% & 1,123.9 & 575.5 & 1,123.9 \\
                                & \sys (No Steal)    & 2,130.0 & 1.60$\times$ & 89.3\% &   700.9 & 593.6 &   660.9 \\
                                & {\bfseries \sys}   & {\bfseries 2,170.7} & {\bfseries 1.63$\bm{\times}$} & {\bfseries 91.3\%} & {\bfseries   687.8} & {\bfseries 533.4} & {\bfseries   647.8} ($1.73\times$ faster) \\
    \bottomrule
  \end{tabular*}
\end{table}
\clearpage\endgroup

\end{document}